%% file: main.tex
\pdfoutput=1

\documentclass{article}

\usepackage[T1]{fontenc}
\usepackage{microtype}
\usepackage{graphicx}
\usepackage{subcaption}
\usepackage{booktabs}
\usepackage{multirow}
\usepackage{xcolor}
\usepackage{colortbl}
\usepackage{tikz}

\definecolor{dleapbg}{HTML}{EBF3FD}
\definecolor{subhdrbg}{HTML}{F3F5F8}
\definecolor{taugray}{HTML}{4B5563}
\definecolor{hblow}{HTML}{94A3B8}
\definecolor{hbmid}{HTML}{5B8BD4}
\definecolor{hbhigh}{HTML}{1F5FBF}
\definecolor{txtlow}{HTML}{6B7280}
\newcommand{\tsep}{\textcolor{black!32}{/}}
\newcommand{\hbempty}{\tikz[baseline=-0.66ex]\draw[hblow,line width=0.58pt] (0,0) circle (0.47ex);\hspace{0.38em}}
\newcommand{\hbhalf}{\tikz[baseline=-0.66ex]{\fill[hbmid] (0,0.47ex) arc (90:270:0.47ex) -- cycle;\draw[hbmid,line width=0.58pt] (0,0) circle (0.47ex);}\hspace{0.38em}}
\newcommand{\hbfull}{\tikz[baseline=-0.66ex]\filldraw[hbhigh,line width=0.58pt] (0,0) circle (0.47ex);\hspace{0.38em}}

\usepackage[hyphens]{url}
\usepackage{hyperref}

\usepackage[preprint]{icml2027}

\ifdefined\ispreprint
  \hypersetup{pdfsubject={Preprint}}
\fi

\usepackage{amsmath}
\usepackage{amssymb}
\usepackage{mathtools}
\usepackage{amsthm}
\usepackage[capitalize,noabbrev]{cleveref}
\crefname{equation}{Eq.}{Eqs.}
\Crefname{equation}{Eq.}{Eqs.}
\crefname{appendix}{Appendix}{Appendices}
\Crefname{appendix}{Appendix}{Appendices}

\theoremstyle{plain}
\newtheorem{theorem}{Theorem}[section]
\newtheorem{proposition}{Proposition}[section]

\theoremstyle{definition}

\theoremstyle{remark}

\newcommand{\sx}{\ensuremath{\times}}
\newcommand{\inlinenum}[1]{\textit{(#1)}}
\newcommand*\circled[1]{\tikz[baseline=(char.base)]{\node[shape=circle,draw,inner sep=0.8pt,line width=0.55pt,font=\scriptsize\bfseries] (char) {#1};}}

\makeatletter\@beginparpenalty=10000\makeatother

\icmltitlerunning{DLeap: Scaling Parallel Speculative Decoding via Conditional Context Retrieval}

\begin{document}

\twocolumn[
  \icmltitle{DLeap: Scaling Parallel Speculative Decoding \texorpdfstring{\\}{}via Conditional Context Retrieval}

  \begin{icmlauthorlist}
    \icmlauthor{Hao-Cong Wu}{nju,stepfun}
    \icmlauthor{Yu-Yang Qian}{nju}
    \icmlauthor{Song Yuan}{stepfun}
    \icmlauthor{Kunling He}{stepfun}
    \icmlauthor{Lanxiang Hu}{ucsd}
    \icmlauthor{Changyi Wan}{stepfun}\\
    \icmlauthor{Wuxun Xie}{stepfun}
    \icmlauthor{Daxin Jiang}{stepfun}
    \icmlauthor{Hao Zhang}{ucsd}
    \icmlauthor{Yibo Zhu}{stepfun}
    \icmlauthor{Peng Zhao}{nju}
  \end{icmlauthorlist}

  \icmlaffiliation{nju}{School of Artificial Intelligence, Nanjing University}
  \icmlaffiliation{stepfun}{StepFun}
  \icmlaffiliation{ucsd}{UC San Diego}

  \icmlcorrespondingauthor{Peng Zhao}{zhaop@lamda.nju.edu.cn}

  \icmlkeywords{Speculative Decoding, Large Language Models, Parallel Drafting, Inference Acceleration}

  \vskip 0.18in
]

\printAffiliationsAndNotice{}

\input{sections/00_abstract}
\input{sections/01_intro}
\input{sections/02_preliminaries}
\input{sections/03_method}
\input{sections/05_experiments}
\input{sections/06_analysis}
\input{sections/07_related_conclusion}

\bibliography{refer}
\bibliographystyle{icml2027}

\newpage
\appendix
\crefalias{section}{appendix}
\crefalias{subsection}{appendix}
\onecolumn
\input{sections/08_appendix}

\end{document}

%% file: sections/00_abstract.tex
\begin{abstract}
Speculative decoding faces a fundamental tension between drafting parallelism and inter-token causality. Autoregressive drafters preserve strong causality by conditioning each token on preceding ones at the cost of sequential latency, whereas block-parallel drafters achieve single-pass speed by predicting positions independently, causing acceptance to drop rapidly along the block. Bridging both remains challenging because strong causal conditioning requires sequential token decisions, forcing prior designs to sacrifice parallel speed or settle for weak dependencies. We present \textbf{DLeap}, which achieves both single-pass parallelism and strong causality by reformulating block-parallel drafting as candidate recall followed by parallel conditional context retrieval. Because one parallel backbone pass already captures most target tokens in a compact candidate pool per position, DLeap's \emph{Conditional Refinement Layer (CRL)} queries the cached context in parallel across top candidate predecessors at all positions to re-rank each pool. A \emph{Role-Aligned Loss} trains the drafter jointly from scratch, prioritizing candidate recall in the backbone and conditional accuracy in CRL. To avoid wasting target compute under high concurrency, DLeap pairs CRL's conditional probabilities with a lightweight \emph{Null Candidate} probe for calibrated dynamic verification that truncates low-acceptance draft suffixes. Across dense and MoE targets up to 196B parameters, DLeap outperforms prior parallel and built-in drafters, reaching average speedups of up to 5.04\sx{} on \mbox{Qwen3-8B} and 2.67\sx{} on \mbox{Qwen3.8-27B}, peaking at 7.44\sx{} and 2.93\sx{}, while lifting high-concurrency mean speedup by up to 27\%. Project resources and checkpoints are available at \url{https://github.com/LAMDA-effML/DLeap}.
\end{abstract}

%% file: sections/01_intro.tex
\section{Introduction}
\label{sec:intro}

\begin{figure}[t]
  \centering
  \includegraphics[width=\columnwidth]{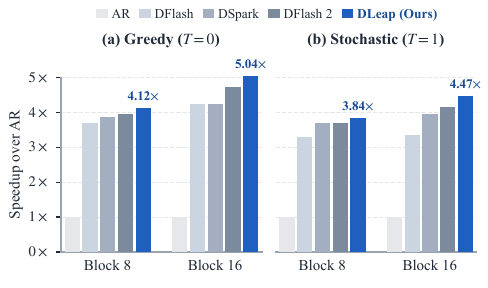}
  \caption{Mean end-to-end speedup over autoregressive (AR) decoding across nine benchmarks on Qwen3-8B at a concurrency of one on an NVIDIA H200 GPU. Scaling from Block~8 to Block~16 widens \textbf{DLeap}'s lead under both greedy ($T{=}0$) and stochastic ($T{=}1$) decoding.}
  \label{fig:intro_speedup}
\end{figure}

Speculative decoding losslessly accelerates autoregressive Large Language Model (LLM) inference by pairing a fast draft model with parallel target verification~\cite{ICML'23:Speculative,arxiv'23:speculative-sampling}. Across existing designs, however, drafters face a fundamental tension between \emph{drafting parallelism} and \emph{inter-token causality}. At one extreme, autoregressive drafters, including Multi-Token Prediction (MTP) modules~\cite{ICML'24:Gloeckle,arxiv'24:DeepSeek-V3} and the EAGLE family~\cite{EMNLP'24:EAGLE-2,ICML'24:EAGLE,NeurIPS'25:EAGLE-3}, generate draft tokens one by one while attending to the context, achieving strong causality and high per-step acceptance at the cost of sequential latency that grows with draft length. At the other extreme, block-parallel drafters such as DFlash~\cite{ICML'26:DFlash} and DFlare~\cite{EMNLP'26:DFlare} propose an entire block of $N$ tokens in one forward pass, but predict all positions independently without inter-token causality. Whenever multiple continuations are plausible, acceptance decays sharply at deeper positions, preventing clean speedup scaling to longer draft blocks (\cref{fig:intro_speedup}).

\begin{table}[t]
  \centering
  \caption{Taxonomy of speculative drafters along drafting parallelism and inter-token causality. \emph{Parallelism} characterizes execution across draft positions, while \emph{Causality} reflects how each position conditions on preceding draft tokens: \emph{None} (independent predictions), \emph{Weak} (inter-token dependencies without context attention), or \emph{Strong} (joint conditioning via context attention).}
  \label{tab:paradigms}
  \vskip 0.06in
  \small
  \renewcommand{\arraystretch}{1.16}
  \setlength{\tabcolsep}{6.0pt}
  \begin{tabular}{lll}
    \toprule
    \textbf{Parallelism} & \textbf{Causality} & \textbf{Methods} \\
    \midrule
    \hbempty\textcolor{txtlow}{AR}      & \hbfull Strong                  & MTP, EAGLE \\
    \hbfull Parallel                    & \hbempty\textcolor{txtlow}{None}& DFlash, DFlare \\
    \addlinespace[1.5pt]
    \arrayrulecolor{black!18}\hline\arrayrulecolor{black}
    \addlinespace[1.5pt]
    \hbhalf Semi-AR                     & \hbhalf Weak                    & DSpark, Domino, DFly \\
    \hbfull Parallel                    & \hbhalf Weak                    & DFlash 2, LiLiCorr, DCOCO \\
    \hbhalf Semi-AR                     & \hbfull Strong                  & DFly2 \\
    \rowcolor{dleapbg}
    \hbfull\textbf{Parallel}            & \hbfull\textbf{Strong}          & \textbf{DLeap (Ours)} \\
    \bottomrule
  \end{tabular}
\end{table}

Recent efforts to bridge these two paradigms still sacrifice either parallelism or causal strength (\cref{tab:paradigms}). We distinguish \emph{weak causality}, which models inter-token dependencies without context attention, from \emph{strong causality}, which couples predecessor conditioning with context attention. Under weak causality, semi-autoregressive heads such as DSpark~\cite{misc'26:DSpark}, Domino~\cite{EMNLP'26:Domino}, and DFly~\cite{arxiv'26:AngelSpec} step through the block sequentially, while parallel selectors including DFlash~2~\cite{misc'26:DFlash2}, LiLiCorr~\cite{arxiv'26:LiLiCorr}, and DCOCO~\cite{arxiv'26:DCOCO} score candidate transitions or lattices in one pass. Even when incorporating pre-computed hidden states, these heads do not attend to the context conditioned on a preceding draft token, limiting acceptance gains as the block grows. Conversely, DFly2~\cite{arxiv'26:DFly2} achieves strong causality on top of a parallel backbone for short blocks on sparse-attention targets, but executes intra-block correction token by token across the block, reintroducing sequential latency that scales linearly with draft length.

We show that block-parallel drafting can achieve both single-pass parallelism and strong causality when viewed as \emph{candidate recall} followed by \emph{conditional context retrieval} rather than sequential generation. Even when a parallel backbone's top-1 prediction fails at deeper positions, the target token already lies inside a small top-$K$ candidate pool at each position in most cases, while methods with weak causality leave much of this candidate recall unrecovered. Strong causal dependencies can therefore be restored by re-ranking these candidate pools against the cached context instead of generating tokens sequentially across the full vocabulary.

Guided by this retrieval perspective, we introduce \textbf{DLeap}, a block-parallel speculative decoding framework. After a recall backbone proposes a top-$K$ candidate pool per position in one forward pass, a \emph{Conditional Refinement Layer (CRL)} pairs each position with the top-$K_a$ candidate predecessors from the preceding position and re-attends to the cached context across all pairs simultaneously in a single batched pass. Once CRL populates these conditional score tables in parallel, selecting a coherent draft sequence reduces to a fast table lookup across positions, delivering strong causality at single-pass speed. We train all components jointly from scratch with a \emph{Role-Aligned Loss} that supervises the backbone for broad candidate recall rather than top-1 accuracy while training CRL for conditional selection accuracy. Moreover, verifying fixed-length blocks under high concurrency wastes target compute on low-acceptance draft suffixes. DLeap truncates these suffixes through calibrated dynamic verification, combining CRL's conditional probabilities with a lightweight \emph{Null Candidate} probe that accounts for target tokens falling outside the candidate pool.

Integrated into vLLM~\cite{SOSP'23:PagedAttention} with standard causal verification and CUDA graphs, DLeap scales cleanly to long draft blocks (\cref{fig:intro_speedup}) and consistently outperforms DFlash, DSpark, DFlash~2, and built-in MTP across \mbox{Qwen3-8B}, \mbox{Qwen3.8-27B}, and the 196B MoE \mbox{Step-3.7-Flash} under both greedy and stochastic decoding. At a concurrency of one, DLeap reaches average speedups of up to 5.04\sx{} on \mbox{Qwen3-8B} and 2.67\sx{} on \mbox{Qwen3.8-27B}, peaking at 7.44\sx{} and 2.93\sx{}. Under high concurrency, calibrated dynamic verification lifts mean speedup by up to 27\% over fixed-length drafting and outperforms dedicated confidence heads, while DLeap achieves a 2.26\sx{} mean speedup on \mbox{Step-3.7-Flash}.

%% file: sections/02_preliminaries.tex
\section{Background and Key Observations}
\label{sec:prelim}

\begin{figure*}[t]
  \centering
  \includegraphics[width=\textwidth]{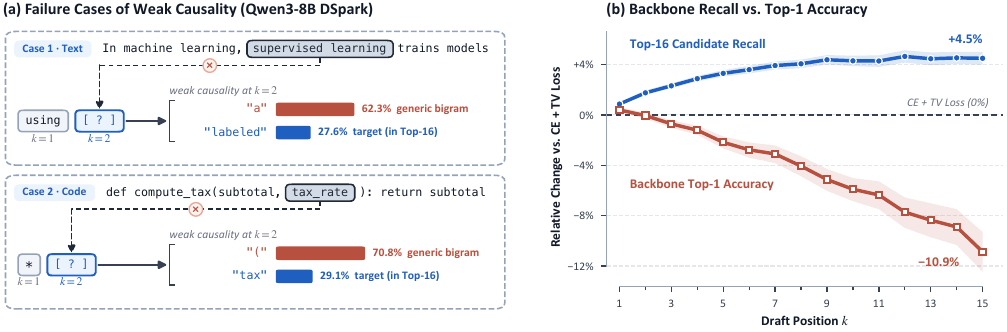}
  \caption{Empirical observations motivating the retrieval view of parallel drafting. \textbf{(a) Observation~1:} Even when the target token lies inside the top-16 candidate pool $\mathcal{C}_k$ and the ground-truth preceding token is given, refinement under weak causality (Qwen3-8B DSpark) does not attend to cached context KV (dashed connectors with $\times$) and favors generic bigrams (\texttt{"using"}$\to$\texttt{"a"}, \texttt{"*"}$\to$\texttt{"("}) over context-specific continuations (\texttt{"labeled"}, \texttt{"tax"}). \textbf{(b) Observation~2:} Replacing the parallel backbone's CE $+$ TV loss with forward KL on Qwen3-8B monotonically lowers backbone top-1 accuracy ($-10.9\%$ at $k{=}15$) while lifting top-16 candidate recall ($+4.5\%$ at $k{=}15$).}
  \label{fig:obs_motivation}
\end{figure*}

\subsection{Speculative Decoding and Block-Parallel Drafting}
\label{sec:bg_spec}

\paragraph{Speculative Decoding.}
Speculative decoding~\cite{ICML'23:Speculative,arxiv'23:speculative-sampling} accelerates a large target model $\mathcal{M}_p$ with a lightweight draft model $\mathcal{M}_q$. Given a prefix ending at anchor token $y_0$, $\mathcal{M}_q$ proposes $N$ draft tokens $d_{1:N}$ from distributions $q_1,\dots,q_N$, and $\mathcal{M}_p$ verifies a prefix $d_{1:n_r}$ of length $n_r \le N$ in one parallel forward pass to produce target distributions $p_1,\dots,p_{n_r+1}$. Verification proceeds left to right: each token $d_k$ is accepted with probability $\min\big(1, p_k(d_k) / q_k(d_k)\big)$, and at the first rejection all subsequent tokens are discarded and a corrected token is resampled from the residual distribution $\max(0, p_k - q_k)$. This scheme guarantees an output distribution strictly identical to $\mathcal{M}_p$ while committing $\tau \ge 1$ tokens per round on average, including the target model's bonus token. At batch concurrency $c$, the per-request latency per generated token is
\begin{equation}
  \label{eq:tpot}
  T_{\mathrm{tok}}(c, B) \;=\; \frac{T_{\mathrm{draft}}(c) + T_{\mathrm{verify}}(c + B)}{\mathbb{E}[\tau(B)]},
\end{equation}
where $B = \sum_{r=1}^c n_r$ is the total number of draft tokens across all $c$ active requests, and each request inputs its anchor token $y_0$ alongside $n_r$ draft tokens, totaling $c + B$ tokens verified by $\mathcal{M}_p$.

\paragraph{Block-Parallel Drafters.}
Unlike autoregressive drafters whose drafting cost grows linearly with $N$, a block-parallel drafter~\cite{ICML'26:DFlash} feeds $[y_0, \texttt{MASK}, \dots, \texttt{MASK}]$ into an $L$-layer Transformer and predicts all $N$ positions in a single pass, sharing the frozen token embeddings $E \in \mathbb{R}^{V \times D}$ and output head $W_{\mathrm{out}} \in \mathbb{R}^{V \times D}$ with $\mathcal{M}_p$. Target context enters the drafter's attention layers as \emph{cached context KV}, via projected full-context KV~\cite{ICML'26:DFlash}, sliding-window KV~\cite{misc'26:DSpark}, or shared sparse KV~\cite{arxiv'26:DFly2}. Let $h_k^{L} \in \mathbb{R}^D$ and $\ell_k \in \mathbb{R}^V$ denote the backbone's final hidden state and marginal logits at draft position $k \in \{1,\dots,N\}$, with top-$K$ candidate pool $\mathcal{C}_k = \mathrm{TopK}(\ell_k, K)$. Writing $g_k = \arg\max_{v \in \mathcal{V}} p_k(v)$ for the target greedy token, we refer to the fraction of positions with $g_k \in \mathcal{C}_k$ as \emph{top-$K$ candidate recall}. Following DFlash~\cite{ICML'26:DFlash}, we denote blocks containing one anchor slot plus $N{=}7$ or $N{=}15$ draft positions as Block~8 and Block~16, whereas DSpark~\cite{misc'26:DSpark} omits the anchor slot and denotes $N{=}7$ as Block~7.

\subsection{Key Observations}
\label{sec:key_obs}

Without knowing earlier draft tokens, multiple continuations remain plausible at later positions, making a single parallel pass poorly suited for exact top-1 prediction yet naturally suited for \emph{candidate recall}. Viewing block-parallel drafting as candidate recall followed by conditional context retrieval connects two empirical observations (\cref{fig:obs_motivation}): at inference time, parallel backbones already capture most target tokens in a small candidate pool, whereas weak causality leaves much of this recall unrecovered without context attention; during training, optimizing the backbone for top-1 accuracy directly conflicts with candidate recall.

\paragraph{Observation 1.}
\emph{Parallel backbones achieve high top-$K$ candidate recall, but refinement under weak causality leaves a large gap.}
Evaluating a representative drafter with weak causality, the official Qwen3-8B DSpark (Block~7), on MT-Bench, its parallel backbone's top-16 candidate pool $\mathcal{C}_k$ already captures $93.8\%$ of target tokens at the first draft position ($k{=}1$) and still retains $62.6\%$ at the seventh ($k{=}7$); even when the backbone's top-1 prediction is incorrect, the target greedy token $g_k$ remains inside $\mathcal{C}_k$ in $52\%$--$85\%$ of cases, consistent with prior findings~\cite{arxiv'26:DCOCO}. Yet modeling only local transitions without context attention reaches only $35.5\%$ accuracy at $k{=}7$, leaving a $27.1$-point gap below top-16 candidate recall. As illustrated on real text and code examples in \cref{fig:obs_motivation}a, even when $\mathcal{C}_k$ contains the target token and the ground-truth preceding token is given, DSpark's local head overwhelmingly favors generic bigrams over context-specific continuations; \cref{app:case_study} provides a detailed side-by-side comparison against DLeap on both examples.

\begin{figure*}[t]
  \centering
  \includegraphics[width=\textwidth]{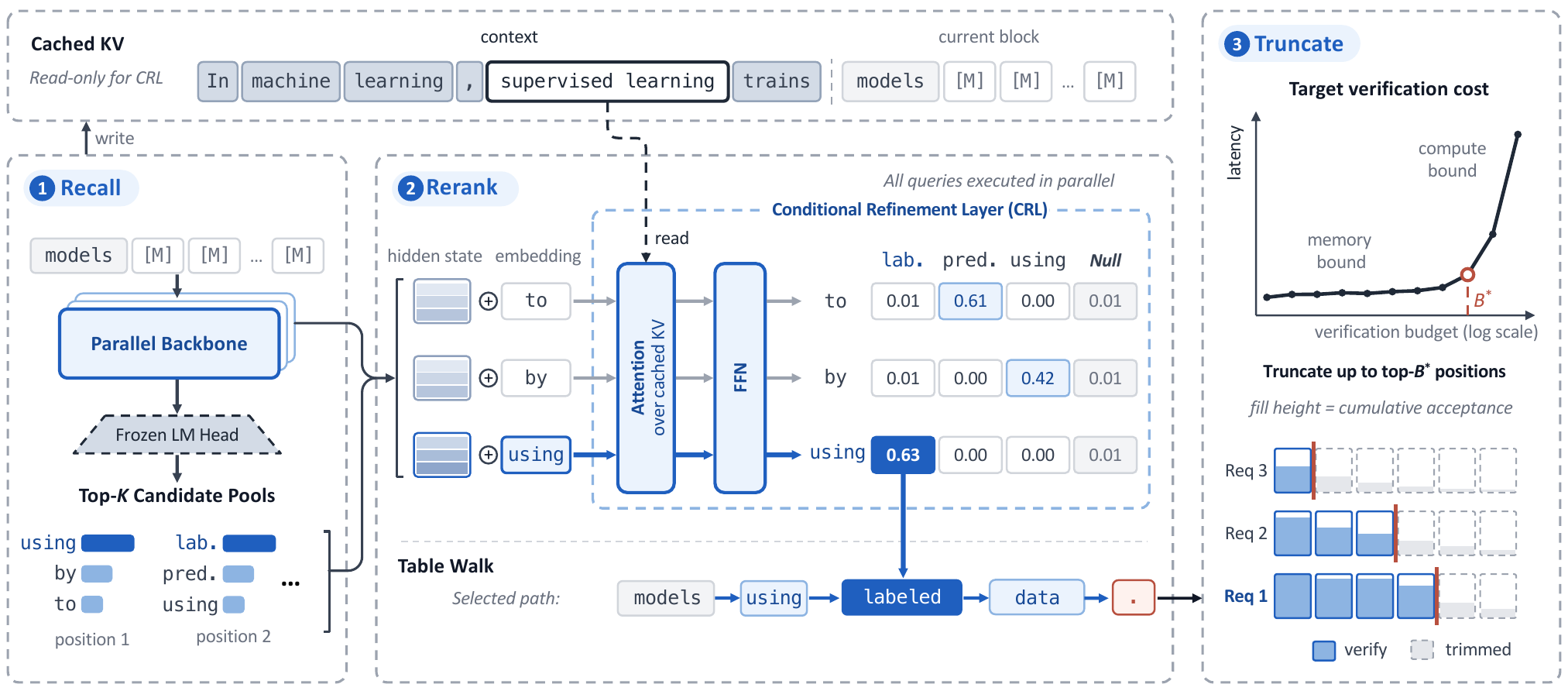}
  \caption{Overview of \textbf{DLeap} on the running example of \cref{fig:obs_motivation}. \textbf{(1) Recall:} the block-parallel backbone drafts all positions at once and retains a top-$K$ candidate pool per position. \textbf{(2) Rerank:} in one batched pass, the Conditional Refinement Layer (CRL) queries cached KV states (read-only) for each position paired with its top-$K_a$ preceding candidates to score the candidate pool and a \emph{Null} candidate, after which a fast table walk selects the drafted sequence. \textbf{(3) Truncate:} calibrated prefix acceptance probabilities rank all draft positions across the batch, keeping only the top-$B^*$ positions to balance expected accepted tokens against target verification latency. Bar lengths, scores, and curves are illustrative; exact measurements on this example are reported in \cref{app:case_study}.}
  \label{fig:crl_pipeline}
\end{figure*}

\paragraph{Observation 2.}
\emph{Optimizing the backbone for top-1 accuracy conflicts with top-$K$ candidate recall.}
Conventional parallel drafters~\cite{ICML'26:DFlash,misc'26:DSpark,misc'26:DFlash2} supervise the backbone with single-token cross-entropy (CE), alone or combined with total-variation (TV) distance, directly targeting per-position token acceptance rather than candidate recall. Under the retrieval perspective, however, the backbone's primary role is not top-1 accuracy at every position, but keeping plausible continuations reachable inside $\mathcal{C}_k$ for conditional context retrieval. \cref{fig:obs_motivation}b tests this implication directly on Qwen3-8B ($N{=}15$) by holding the drafter architecture and training data fixed while replacing the acceptance-oriented CE $+$ TV backbone loss with forward KL (\cref{sec:dissociation}). Notably, making the backbone a \emph{worse} next-token predictor, with top-1 accuracy dropping monotonically down to $-10.9\%$ at $k{=}15$, raises top-16 candidate recall by up to $+4.5\%$ at $k{=}15$. Candidate recall and conditional token selection therefore have opposing training objectives and should be decoupled.

Together, these two observations motivate a decoupled retrieval pipeline that achieves strong causality in parallel: a backbone trained for broad candidate recall, paired with a parallel refinement layer that queries cached context KV conditioned on candidate predecessors. In \cref{sec:method_crl}, we introduce \textbf{DLeap} to realize this pipeline end-to-end, together with calibrated dynamic verification for high-concurrency serving.

%% file: sections/03_method.tex
\section{Our Method: DLeap}
\label{sec:method_crl}

DLeap decomposes parallel speculative decoding into three stages: \inlinenum{i} a \emph{recall backbone} that produces a top-$K$ candidate pool at each draft position, \inlinenum{ii} a \emph{Conditional Refinement Layer (CRL)} that re-ranks these candidates by re-attending to the context (\cref{sec:crl}), and \inlinenum{iii} \emph{Null Candidate calibration} that produces calibrated per-position acceptance signals for dynamic verification (\cref{sec:dyn_verify}). We train all components jointly from scratch (\cref{sec:ral}).

\paragraph{Candidate Recall Backbone.}
Given the verified anchor token $y_0$ and $N$ masked draft positions, the recall backbone processes the input block $[y_0, \texttt{MASK}, \dots, \texttt{MASK}]$ through an $L$-layer block-parallel Transformer~\cite{ICML'26:DFlash}. Selected intermediate hidden states of the target model are projected into cached context keys and values. At each layer, the draft positions attend jointly to this context KV cache and to all positions within the current block via bidirectional self-attention. At each position $k$, we take the top-$K$ tokens from the backbone's output logits $\ell_k$ as the candidate pool $\mathcal{C}_k = \mathrm{TopK}(\ell_k, K)$, while retaining the final hidden states $h_k^L$ and KV cache $(K^{(L)}, V^{(L)})$ for refinement. Because DLeap reads only $h_k^L$, $\ell_k$, and $(K^{(L)}, V^{(L)})$, it works with any block-parallel backbone~\cite{ICML'26:DFlash,misc'26:DSpark,misc'26:DFlash2}, with or without local convolutions and regardless of whether the first block position holds the anchor or directly predicts the first draft token.

\subsection{Conditional Refinement Layer}
\label{sec:crl}

The recall backbone produces candidate pools $\mathcal{C}_k$ with high coverage in a single forward pass, but predicts all $N$ positions independently without inter-token causality. Achieving strong causality via context retrieval requires position $k$ to re-attend to the cached KV states $(K^{(L)}, V^{(L)})$ conditioned on its predecessor, yet running such conditioning sequentially across $N$ positions would lose the latency advantage of parallel drafting.

However, we do not need to wait for the exact choice at position $k{-}1$. With high probability, that token already lies among the top-$K_a$ candidates of the preceding position:
\begin{equation}
  \label{eq:pred_set}
  \mathcal{P}_k =
  \begin{cases}
    \{y_0\}, & k = 1, \\
    \mathrm{TopK}(\ell_{k-1}, K_a) \subseteq \mathcal{C}_{k-1}, & k \ge 2,
  \end{cases}
\end{equation}
where the first draft position conditions directly on the known anchor $y_0$. Rather than stepping through positions sequentially, CRL evaluates all $Q_{\mathrm{tot}} = 1 + (N{-}1)K_a$ position and predecessor pairs $(k, a)$ simultaneously in one batched pass, as illustrated in \cref{fig:crl_pipeline}.

\paragraph{Parallel Conditional Querying.}
For each pair $(k, a)$ with $a \in \mathcal{P}_k$, CRL injects the projected embedding of predecessor $a$ into $h_k^L$ and applies one refinement layer with read-only attention over $(K^{(L)}, V^{(L)})$, which comprises both the cached prefix context and the current draft block's KV states:
\begin{equation}
  \label{eq:crl_refine}
  \begin{aligned}
    z_{k,a}  &= h_k^L + W_e E[a], \\
    z'_{k,a} &= z_{k,a} + W_c^O \operatorname{Attn}\!\big(q_{k,a},\, K^{(L)},\, V^{(L)}\big), \\
    x_k(a)   &= z'_{k,a} + \mathrm{FFN}_c(z'_{k,a}),
  \end{aligned}
\end{equation}
where $q_{k,a} = \mathrm{RoPE}_{t_k}(W_c^Q z_{k,a})$ at draft sequence index $t_k$, $\mathrm{FFN}_c$ is a standard feed-forward network, and normalization layers are omitted for brevity (full details in \cref{app:additional}). The refined state then scores only the recalled candidates in $\mathcal{C}_k$:
\begin{equation}
  \label{eq:crl_score}
  S_k(a, b) = x_k(a)^\top W_{\mathrm{out}}[b], \qquad \forall\, b \in \mathcal{C}_k.
\end{equation}
Because CRL reads $(K^{(L)}, V^{(L)})$ without writing back to the KV cache, all $Q_{\mathrm{tot}}$ refinement queries remain mutually independent and execute in parallel. We zero-initialize $W_e$, $W_c^O$, and the output projection of $\mathrm{FFN}_c$ so that $S_k(a,b) = \ell_k(b)$ at initialization, preserving the unrefined backbone behavior at the start of training.

\paragraph{Lightweight Table Walk.}
Once CRL computes the conditional score tables $\{S_k\}_{k=1}^N$ in parallel, decoding the draft block $d_{1:N}$ reduces to a fast sequential lookup starting from $d_0 = y_0$. At each position $k = 1,\dots,N$, we form the conditional proposal distribution over $\mathcal{C}_k$:
\begin{equation}
  \label{eq:walk_dist}
  q_k(b \mid d_{k-1}) = \mathrm{softmax}_{b \in \mathcal{C}_k}\!\big(S_k(d_{k-1}, b) / T\big).
\end{equation}
We choose $d_k = \arg\max_{b \in \mathcal{C}_k} S_k(d_{k-1}, b)$ for greedy decoding at $T{=}0$, or sample $d_k \sim q_k(\cdot \mid d_{k-1})$ at $T{>}0$. In the rare event that $d_{k-1} \notin \mathcal{P}_k$, position $k$ falls back to the unrefined backbone logits $\ell_k$. Complete inference pseudocode for both $T{=}0$ and $T{>}0$, together with a proof that DLeap's sparse top-$K$ proposal and fallback remain strictly lossless with respect to $\mathcal{M}_p$, is provided in \cref{alg:dleap_draft,alg:dleap_verify} and \cref{thm:dleap_lossless}. Because all attention and MLP computation runs in one batched pass and the walk inspects only $K$ scalar scores per position, CRL adds minimal latency overhead, as verified in \cref{sec:latency_breakdown}. Sensitivity to $K_a$ and out-of-pool sampling at $T{>}0$ are analyzed in \cref{sec:ka_sensitivity,app:tail_proposal}.

\subsection{Null Candidate Calibration}
\label{sec:dyn_verify}
\label{sec:null_cand}

At low concurrency, target verification is bound by memory bandwidth, so verifying all $N$ draft tokens minimizes $T_{\mathrm{tok}}$ in \cref{eq:tpot}. At high concurrency, however, verifying fixed long blocks across many active requests pushes $\mathcal{M}_p$ into the compute-bound regime and wastes compute on low-acceptance draft suffixes; for example, fixed-length Block~16 DFlash drops to $0.90\sx$ of AR at $c{=}96, T{=}1$ (\cref{tab:high_c_8b}). High-concurrency serving therefore requires dynamic verification that truncates low-acceptance suffixes using well-calibrated per-position acceptance probabilities. Prior methods train separate confidence or length heads to predict acceptance directly~\cite{misc'26:DSpark,ICLR'27:AdaFlash}.

In DLeap, however, CRL already outputs a conditional distribution $\tilde{q}_k(b \mid d_{k-1}) = \mathrm{softmax}(S_k(d_{k-1}, \cdot))[b]$ over $\mathcal{C}_k$, so its top probability $\max_{b \in \mathcal{C}_k} \tilde{q}_k(b \mid d_{k-1})$ directly reflects selection confidence within the pool (\cref{tab:null_ablation,sec:head_vs_self}). The remaining calibration gap comes from \emph{recall misses}, where the target token falls outside $\mathcal{C}_k$: because this softmax normalizes solely over $\mathcal{C}_k$, it implicitly assumes the target token lies inside $\mathcal{C}_k$ and systematically overestimates true per-position acceptance. As \cref{tab:recall_miss} shows, recall misses account for $45\%$--$80\%$ of this overestimation and vary $3.4\sx$ across domains, from $1.74\%$ on GSM8K to $5.98\%$ on MT-Bench, so a single global temperature cannot calibrate $\tilde{q}_k$ across tasks.

\begin{table}[t]
  \centering
  \caption{Overestimation of per-position acceptance probability by raw CRL scores ($\max \tilde{q}_k$, mean predicted minus actual acceptance rate over valid prefix positions at $T{=}0$) on Qwen3-8B (Block~16). Multiplying by the empirical per-position recall rate removes $45\%$--$80\%$ of this overestimation across domains.}
  \label{tab:recall_miss}
  \vskip 0.06in
  \resizebox{\columnwidth}{!}{%
    \setlength{\tabcolsep}{4.5pt}
    \begin{tabular}{@{}lccc@{}}
      \toprule
      Metric & GSM8K & LCB & MT-Bench \\
      \midrule
      Recall miss rate ($g_k \notin \mathcal{C}_k$) & 1.74\% & 2.82\% & 5.98\% \\
      Overestimation (raw $\max \tilde{q}_k$)       & +3.34\% & +5.66\% & +6.07\% \\
      Overestimation ($\times$ empirical recall)    & +1.76\% & +3.10\% & +1.21\% \\
      \textbf{Overestimation reduced}               & \textbf{47\%} & \textbf{45\%} & \textbf{80\%} \\
      \bottomrule
    \end{tabular}%
  }
\end{table}

Rather than discarding CRL's conditional distribution in favor of a separate confidence head, we retain ${\max_{b \in \mathcal{C}_k} \tilde{q}_k(b \mid d_{k-1})}$ for in-pool confidence and add a virtual \emph{Null Candidate} alongside the $K$ candidates in $\mathcal{C}_k$ solely to estimate recall misses. A linear readout over CRL's refinement state $x_k(d_{k-1})$ predicts the recall miss logit $\delta_k = x_k(d_{k-1})^\top w_{\mathrm{null}} + \beta_k$, where $w_{\mathrm{null}} \in \mathbb{R}^D$ and $\beta_k \in \mathbb{R}$ are trained jointly with the drafter in \cref{sec:ral}. Multiplying the predicted recall probability $1 - \sigma(\delta_k)$ by CRL's top in-pool probability yields the calibrated acceptance score:
\begin{equation}
  \label{eq:calibrated_prob}
  \hat{q}_k \;=\; \underbrace{\big(1 - \sigma(\delta_k)\big)}_{\text{Recall prob.}} \cdot \underbrace{\max_{b \in \mathcal{C}_k} \tilde{q}_k(b \mid d_{k-1})}_{\text{In-pool confidence}}.
\end{equation}
This score estimates per-position acceptance probability under greedy decoding and serves as a calibrated scheduling proxy under stochastic sampling (\cref{sec:head_vs_self}). At inference time, $\delta_k$ is computed alongside the $K$ candidate scores at negligible cost, requires no external calibration set, and leaves the recall backbone unchanged.

\paragraph{Dynamic Verification at High Concurrency.}
\label{sec:top_b_trunc}
Following vLLM's dynamic verification scheduler~\cite{misc'26:vllm-adaptive}, we convert $\hat{q}_{r,k}$ into per-request verified lengths $n_r$ at serving time. Because verification stops at the first rejection, the cumulative product $\hat{S}_{r, i} = \prod_{k=1}^{i} \hat{q}_{r, k}$ forms a monotonic prefix survival score that ranks the expected marginal value of verifying position $i$. Given measured drafting and verification latencies $T_{\mathrm{draft}}(c)$ and $T_{\mathrm{verify}}(c + B)$, the scheduler maximizes estimated batch throughput $c / T_{\mathrm{tok}}$ by choosing the global verification budget $B^*$ from the previous decode step's scores $\hat{S}^{(t-1)}$ to avoid CPU--GPU synchronization:
\begin{equation}
  \label{eq:global_top_b}
  B^* \;=\; \arg\max_{B \in [0, c N]} \frac{c + \sum_{(r, i) \in \mathrm{Top\text{-}}B} \hat{S}^{(t-1)}_{r, i}}{T_{\mathrm{draft}}(c) + T_{\mathrm{verify}}(c + B)}.
\end{equation}
On the GPU, the scheduler then verifies the global top-$B^*$ positions across the current batch's curves $\hat{S}_{r,i}$. Because $\hat{S}_{r,i}$ is non-increasing along each request and each $\hat{q}_{r,k}$ depends only on the preceding draft token $d_{r,k-1}$, this selection always forms a contiguous prefix $d_{r,1:n_r}$ per request (\cref{prop:prefix_valid}) and preserves the exact target output distribution at both $T{=}0$ and $T{>}0$ (\cref{prop:lossless_trunc}).

\subsection{Joint Training}
\label{sec:ral}

As established in Observation~2 (\cref{fig:obs_motivation}b), supervising the parallel backbone with acceptance-oriented objectives such as single-token cross-entropy or TV loss~\cite{ICML'26:DFlash,misc'26:DSpark,misc'26:DFlash2} concentrates probability mass on a single top-1 prediction and hurts top-$K$ candidate recall~\cite{arxiv'26:MDraft}. In DLeap, however, the three modules serve distinct roles at inference time: the backbone recalls the candidate pool $\mathcal{C}_k$, CRL performs conditional selection within $\mathcal{C}_k$, and the Null Candidate probe estimates recall misses. Matching each module's supervision to its inference-time role resolves this training conflict.

Recall that $p_k$ denotes the frozen target distribution at position $k$ and $g_k = \arg\max_v p_k(v)$ the target greedy token. Let $y_{k-1}$ denote the ground-truth predecessor and $w_k = e^{-(k-1)/\gamma} / \sum_{j=1}^{N} e^{-(j-1)/\gamma}$ the normalized position decay weight~\cite{ICML'26:DFlash}. We jointly train all three components of DLeap from scratch under a \emph{Role-Aligned Loss}:

\paragraph{\circled{1} Recall Backbone ($\mathcal{L}_{\mathrm{recall}}$).}
We supervise the backbone's marginal distribution $\bar{q}_k = \mathrm{softmax}(\ell_k)$ with full-vocabulary forward KL divergence:
\begin{equation}
  \label{eq:ral_recall}
  \mathcal{L}_{\mathrm{recall}} = \sum_{k=1}^{N} w_k\,\mathrm{KL}(p_k \,\|\, \bar{q}_k).
\end{equation}
Because forward KL is mass-covering, it penalizes missed support and encourages high top-$K$ candidate recall in $\mathcal{C}_k$.

\paragraph{\circled{2} Conditional Refinement Layer ($\mathcal{L}_{\mathrm{crl}}$).}
Under prefix verification, position $k$ affects the accepted prefix only when positions $1,\dots,k{-}1$ are all accepted, so any predecessor reached on an active verification path is a token accepted by $\mathcal{M}_p$. Conditioning CRL on ground-truth predecessors $y_{k-1}$ therefore aligns training with verified inference paths, avoiding exposure bias under greedy decoding while requiring only one refinement query per position. Writing $\tilde{q}_k = \tilde{q}_k(\cdot \mid y_{k-1})$ for brevity, we combine conditional cross-entropy with TV loss over valid positions ($m_k = 1$):
\begin{equation}
  \label{eq:ral_crl}
  \mathcal{L}_{\mathrm{crl}} = \sum_{k:\, m_k = 1} w_k \big[-\!\log \tilde{q}_k(g_k) + \|\tilde{q}_k - p_k\|_1\big],
\end{equation}
where $m_k = \mathbb{I}[y_{k-1} \in \mathcal{C}_{k-1}] \cdot \mathbb{I}[g_k \in \mathcal{C}_k]$ with $\mathcal{C}_0 \coloneqq \{y_0\}$. Supervising CRL over all predecessors in the full top-$K$ pool $\mathcal{C}_{k-1}$ ($K{=}16$) intentionally broadens training coverage so that the inference-time predecessor fan-out $K_a \le K$ (default $K_a{=}4$) can be tuned freely without retraining (\cref{sec:ka_sensitivity}). Because $\tilde{q}_k$ is supported strictly on $\mathcal{C}_k$ and assigns zero mass outside it, its TV loss against the full target distribution $p_k$ equals $\|\tilde{q}_k - p_k\|_1 = 2\big(1 - \sum_{b \in \mathcal{C}_k}\min(p_k(b), \tilde{q}_k(b))\big)$. Minimizing this term thus evaluates only $K$ candidates while directly maximizing the exact $T{=}1$ speculative acceptance probability.

\paragraph{\circled{3} Null Candidate Probe ($\mathcal{L}_{\mathrm{null}}$).}
To train the Null Candidate probe for dynamic verification, we apply a stop-gradient operator $\mathrm{sg}[\cdot]$ to the refinement state $x_k(y_{k-1})$ and supervise its recall miss probability with binary cross-entropy:
\begin{align}
  \delta_k(a) &= \mathrm{sg}[x_k(a)]^\top w_{\mathrm{null}} + \beta_k, \nonumber \\
  \mathcal{L}_{\mathrm{null}} &= \frac{\sum_{k=1}^{N} u_k \mathrm{BCE}\!\big(\sigma(\delta_k(y_{k-1})), \mathbb{I}[g_k \notin \mathcal{C}_k]\big)}{\sum_{k=1}^{N} u_k},
  \label{eq:null_loss}
\end{align}
where $u_k = \mathbb{I}[y_{k-1} \in \mathcal{C}_{k-1}]$. Because of $\mathrm{sg}[\cdot]$, $\mathcal{L}_{\mathrm{null}}$ calibrates recall misses without introducing gradient interference into the recall backbone or CRL.

Optimizing the joint objective $\mathcal{L}_{\mathrm{total}} = \mathcal{L}_{\mathrm{recall}} + \mathcal{L}_{\mathrm{crl}} + \mathcal{L}_{\mathrm{null}}$ end-to-end updates the recall backbone and CRL jointly under $\mathcal{L}_{\mathrm{recall}} + \mathcal{L}_{\mathrm{crl}}$ while isolating $\mathcal{L}_{\mathrm{null}}$ via $\mathrm{sg}[\cdot]$, producing a single self-contained checkpoint that needs no post-hoc calibration stage.

%% file: sections/05_experiments.tex
\section{Experiments}
\label{sec:experiments}

We evaluate \textbf{DLeap} across eleven benchmarks, three target model families, multiple draft lengths ($N \in \{5, 7, 15\}$), greedy and stochastic decoding ($T \in \{0, 1\}$), and serving concurrencies ($c \in \{1, 32, 64, 96\}$). Our experiments and analysis (\cref{sec:analysis}) address three core research questions:
\begin{itemize}
  \item[\textbf{Q1:}] Does DLeap achieve higher end-to-end speedup than prior parallel drafters across block sizes, temperatures, and target models?
  \item[\textbf{Q2:}] How well does DLeap scale to high concurrency and large-scale MoE targets, and how effective is Null Candidate calibration for dynamic verification?
  \item[\textbf{Q3:}] Do empirical diagnostics verify that DLeap's retrieval mechanism drives its acceptance gains while keeping drafting latency nearly flat as draft length grows?
\end{itemize}
Hyperparameter sensitivity and secondary diagnostics are deferred to \cref{app:ablations}.

\subsection{Experimental Setup}
\label{sec:exp_setup}

\paragraph{Models.}
We evaluate on three target models spanning distinct scales and attention families: \emph{Qwen3-8B}~\cite{qwen3} (dense GQA, non-thinking, Block~8 and Block~16), \emph{Qwen3.8-27B}~\cite{misc'26:Qwen38-27B} (hybrid GDN + Full Attention, served in FP8 under \texttt{xhigh} thinking mode, Block~8), and \emph{Step-3.7-Flash}~\cite{misc'26:Step37Flash} (196B-total / 11B-active sparse MoE with 3:1 interleaved SWA and Full Attention, served in FP8 on 8$\times$H200 TP8, $N{=}5$). Unless noted otherwise, DLeap uses a 5-layer parallel recall backbone with candidate pool size $K{=}16$ and predecessor count $K_a{=}4$.

\paragraph{Datasets.}
We evaluate across eleven benchmarks spanning three domains: \emph{Math} (GSM8K~\cite{arxiv'21:GSM8K}, MATH-500~\cite{ICLR'24:LetsVerifyStep}, AIME25~\cite{misc'25:aime25}, HMMT25~\cite{NeurIPS'25:MathArena}), \emph{Code} (HumanEval~\cite{arxiv'21:HumanEval}, MBPP~\cite{CoRR'21:mbpp}, LiveCodeBench~\cite{ICLR'25:LiveCodeBench}, SWE-Bench~\cite{ICLR'24:SWE-bench}), and \emph{Chat} (MT-Bench~\cite{NeurIPS'23:MT-Bench}, AlpacaEval~\cite{misc'23:AlpacaEval}, Arena-Hard~\cite{ICML'25:Arena-Hard}).

\paragraph{Contenders.}
We compare DLeap against five baselines:
(i)~\emph{Standard AR} decoding without speculative decoding;
(ii)~\emph{MTP}~\cite{ICML'24:Gloeckle}, the target model's built-in multi-token prediction heads;
(iii)~\emph{DFlash}~\cite{ICML'26:DFlash}, a block-parallel drafter that predicts future tokens independently using target KV injection;
(iv)~\emph{DSpark}~\cite{misc'26:DSpark}, which adds a sequential Markov head and a learned confidence head for adaptive verification; and
(v)~\emph{DFlash~2}~\cite{misc'26:DFlash2}, which augments the parallel backbone with 2-tap dynamic depthwise convolutions and a bilinear path selector over top-$K$ candidates.

\paragraph{Evaluation Protocol.}
On Qwen3-8B, all parallel drafters share the same 5-layer Transformer backbone dimensions (with 2-tap dynamic convolutions in DFlash~2 and DLeap; ablated in \cref{app:conv_ablation}) and are trained from scratch under identical data and optimizer schedules; on Qwen3.8-27B, we compare against built-in MTP~(7), a community DSpark drafter~\cite{misc'26:Qwen38-27B-DSpark} (following DFlash~2's benchmark setup), and official DFlash~2~\cite{misc'26:Qwen38-27B-DFlash2}; on Step-3.7-Flash, we compare DLeap ($N{=}5$) against built-in MTP5 and a DSpark ($N{=}5$) drafter trained with the same recipe in vLLM on 8$\times$H200 (TP8) at maximum concurrency $c{=}64$ under both $T{=}0$ and $T{=}1.0$ ($\text{top\_p}{=}0.95$). All Qwen3-8B and Qwen3.8-27B inference experiments run in vLLM on a single NVIDIA H200 GPU, measuring speedup over standard AR decoding under the same hardware and serving configuration, with lossless probabilistic speculative sampling at $T{=}1$. We report wall-clock speedup over AR and mean accepted length $\tau$ (committed output tokens per round, including the bonus token). Checkpoint URLs, training hyperparameters, per-benchmark request counts, and serving details are provided in \cref{app:additional}.

\begin{table*}[t]
  \centering
  \caption{Low-concurrency ($c{=}1$) wall-clock speedup ($\times$ over AR) / mean accepted length $\tau$ across nine benchmarks on Qwen3-8B (NVIDIA H200). All $T{=}1$ methods use lossless probabilistic speculative sampling. \textbf{Bold} marks the best wall-clock speedup in each block; {\setlength{\fboxsep}{1.5pt}\colorbox{dleapbg}{shaded rows}} highlight DLeap.}
  \label{tab:main_8b_c1}
  \vskip 0.06in
  \renewcommand{\arraystretch}{1.14}
    \resizebox{\textwidth}{!}{%
      \setlength{\tabcolsep}{4.0pt}
      \begin{tabular}{l ccc ccc ccc @{\hspace{9pt}}c}
        \toprule
        & \multicolumn{3}{c}{\textbf{Math}} & \multicolumn{3}{c}{\textbf{Code}} & \multicolumn{3}{c}{\textbf{Chat}} & \textbf{Overall} \\
        \cmidrule(lr){2-4}\cmidrule(lr){5-7}\cmidrule(lr){8-10}\cmidrule(l{9pt}){11-11}
        \textbf{Method} & GSM8K & MATH & AIME25 & HumEval & MBPP & LCB & MT-Bench & Alpaca & Arena-Hard & \textbf{Avg.} \\
        \midrule
        \rowcolor{subhdrbg}
        \multicolumn{11}{l}{\textit{Block 8 ($N{=}7$), Greedy ($T{=}0$)}} \\
        DFlash   & 4.42\sx\tsep 6.01 & 4.44\sx\tsep 5.92 & 3.91\sx\tsep 5.17 & 4.71\sx\tsep 6.55 & 3.78\sx\tsep 5.07 & 3.70\sx\tsep 5.06 & 2.75\sx\tsep 3.65 & 2.56\sx\tsep 3.38 & 2.90\sx\tsep 3.82 & 3.69\sx\tsep 4.96 \\
        DSpark   & 4.58\sx\tsep 6.38 & 4.61\sx\tsep 6.29 & 4.13\sx\tsep 5.58 & 4.83\sx\tsep 6.90 & 4.00\sx\tsep 5.51 & 3.87\sx\tsep 5.43 & 2.91\sx\tsep 3.95 & 2.80\sx\tsep 3.66 & 3.20\sx\tsep 4.15 & 3.88\sx\tsep 5.32 \\
        DFlash 2 & 4.54\sx\tsep 6.37 & 4.77\sx\tsep 6.32 & 4.29\sx\tsep 5.62 & 4.91\sx\tsep 6.81 & 4.11\sx\tsep 5.49 & 3.96\sx\tsep 5.40 & 3.03\sx\tsep 3.99 & 2.86\sx\tsep 3.75 & 3.21\sx\tsep 4.20 & 3.96\sx\tsep 5.33 \\
        \rowcolor{dleapbg}
        \textbf{DLeap} & \textbf{4.83\sx}\tsep 6.59 & \textbf{4.88\sx}\tsep 6.51 & \textbf{4.36\sx}\tsep 5.76 & \textbf{5.07\sx}\tsep 7.05 & \textbf{4.28\sx}\tsep 5.76 & \textbf{4.07\sx}\tsep 5.60 & \textbf{3.21\sx}\tsep 4.26 & \textbf{2.99\sx}\tsep 3.94 & \textbf{3.37\sx}\tsep 4.44 & \textbf{4.12\sx}\tsep 5.55 \\
        \midrule
        \rowcolor{subhdrbg}
        \multicolumn{11}{l}{\textit{Block 8 ($N{=}7$), Stochastic ($T{=}1$)}} \\
        DFlash   & 4.01\sx\tsep 5.32 & 3.80\sx\tsep 4.99 & 3.15\sx\tsep 4.11 & 4.53\sx\tsep 6.19 & 3.44\sx\tsep 4.49 & 3.42\sx\tsep 4.43 & 2.52\sx\tsep 3.18 & 2.32\sx\tsep 2.91 & 2.56\sx\tsep 3.20 & 3.30\sx\tsep 4.31 \\
        DSpark   & 4.46\sx\tsep 6.18 & 4.29\sx\tsep 5.86 & 3.67\sx\tsep 4.98 & 4.73\sx\tsep 6.75 & 3.82\sx\tsep 5.27 & 3.77\sx\tsep 5.17 & 2.93\sx\tsep 3.83 & 2.65\sx\tsep 3.45 & 2.93\sx\tsep 3.81 & 3.70\sx\tsep 5.03 \\
        DFlash 2 & 4.52\sx\tsep 6.09 & 4.35\sx\tsep 5.78 & 3.67\sx\tsep 4.84 & 4.72\sx\tsep 6.54 & 3.85\sx\tsep 5.17 & 3.72\sx\tsep 5.08 & 2.85\sx\tsep 3.78 & 2.61\sx\tsep 3.44 & 3.00\sx\tsep 3.79 & 3.70\sx\tsep 4.95 \\
        \rowcolor{dleapbg}
        \textbf{DLeap} & \textbf{4.66\sx}\tsep 6.33 & \textbf{4.47\sx}\tsep 5.97 & \textbf{3.90\sx}\tsep 5.15 & \textbf{4.90\sx}\tsep 6.82 & \textbf{4.04\sx}\tsep 5.45 & \textbf{3.85\sx}\tsep 5.28 & \textbf{2.99\sx}\tsep 3.98 & \textbf{2.74\sx}\tsep 3.62 & \textbf{3.02\sx}\tsep 3.99 & \textbf{3.84\sx}\tsep 5.18 \\
        \midrule
        \rowcolor{subhdrbg}
        \multicolumn{11}{l}{\textit{Block 16 ($N{=}15$), Greedy ($T{=}0$)}} \\
        DFlash   & 5.63\sx\tsep 7.35 & 5.50\sx\tsep 6.99 & 4.40\sx\tsep 5.54 & 6.19\sx\tsep 8.32 & 4.19\sx\tsep 5.34 & 4.10\sx\tsep 5.37 & 2.77\sx\tsep 3.49 & 2.47\sx\tsep 3.08 & 2.87\sx\tsep 3.59 & 4.24\sx\tsep 5.45 \\
        DSpark   & 5.75\sx\tsep 8.44 & 5.62\sx\tsep 8.03 & 4.35\sx\tsep 6.15 & 6.20\sx\tsep 9.40 & 4.29\sx\tsep 6.17 & 4.17\sx\tsep 6.13 & 2.73\sx\tsep 3.86 & 2.41\sx\tsep 3.38 & 2.83\sx\tsep 3.97 & 4.26\sx\tsep 6.17 \\
        DFlash 2 & 6.23\sx\tsep 8.44 & 6.27\sx\tsep 8.17 & 4.98\sx\tsep 6.41 & 6.89\sx\tsep 9.59 & 4.74\sx\tsep 6.21 & 4.52\sx\tsep 6.08 & 3.05\sx\tsep 3.93 & 2.73\sx\tsep 3.48 & 3.18\sx\tsep 4.06 & 4.73\sx\tsep 6.26 \\
        \rowcolor{dleapbg}
        \textbf{DLeap} & \textbf{6.60\sx}\tsep 9.17 & \textbf{6.61\sx}\tsep 8.75 & \textbf{5.32\sx}\tsep 6.94 & \textbf{7.44\sx}\tsep 10.60 & \textbf{5.04\sx}\tsep 6.72 & \textbf{4.84\sx}\tsep 6.63 & \textbf{3.24\sx}\tsep 4.24 & \textbf{2.89\sx}\tsep 3.74 & \textbf{3.43\sx}\tsep 4.44 & \textbf{5.04\sx}\tsep 6.80 \\
        \midrule
        \rowcolor{subhdrbg}
        \multicolumn{11}{l}{\textit{Block 16 ($N{=}15$), Stochastic ($T{=}1$)}} \\
        DFlash   & 4.37\sx\tsep 5.77 & 4.00\sx\tsep 5.24 & 3.11\sx\tsep 4.05 & 5.21\sx\tsep 7.10 & 3.51\sx\tsep 4.47 & 3.25\sx\tsep 4.21 & 2.35\sx\tsep 2.95 & 2.08\sx\tsep 2.60 & 2.33\sx\tsep 2.92 & 3.36\sx\tsep 4.37 \\
        DSpark   & 5.35\sx\tsep 7.76 & 4.85\sx\tsep 6.94 & 3.97\sx\tsep 5.46 & 6.02\sx\tsep 8.76 & 4.06\sx\tsep 5.63 & 3.89\sx\tsep 5.51 & 2.63\sx\tsep 3.59 & 2.35\sx\tsep 3.18 & 2.65\sx\tsep 3.60 & 3.97\sx\tsep 5.60 \\
        DFlash 2 & 5.67\sx\tsep 7.55 & 5.26\sx\tsep 6.82 & 4.02\sx\tsep 5.16 & 6.23\sx\tsep 8.56 & 4.25\sx\tsep 5.55 & 3.96\sx\tsep 5.30 & 2.75\sx\tsep 3.54 & 2.47\sx\tsep 3.15 & 2.79\sx\tsep 3.56 & 4.16\sx\tsep 5.47 \\
        \rowcolor{dleapbg}
        \textbf{DLeap} & \textbf{6.08\sx}\tsep 8.25 & \textbf{5.52\sx}\tsep 7.28 & \textbf{4.20\sx}\tsep 5.47 & \textbf{6.93\sx}\tsep 9.77 & \textbf{4.58\sx}\tsep 6.09 & \textbf{4.34\sx}\tsep 5.92 & \textbf{2.96\sx}\tsep 3.87 & \textbf{2.61\sx}\tsep 3.38 & \textbf{3.00\sx}\tsep 3.89 & \textbf{4.47\sx}\tsep 5.99 \\
        \bottomrule
      \end{tabular}%
    }
\end{table*}

\begin{table*}[t]
  \centering
  \caption{End-to-end serving on Qwen3.8-27B (Block 8, \texttt{xhigh} thinking, $T{=}1.0$, \texttt{max\_new\_tokens=4096}, H200). Each cell reports wall-clock speedup ($\times$ over AR) / mean accepted length $\tau$; $^\dagger$denotes dynamic verification. \textbf{Bold} marks the best speedup in each concurrency block.}
  \label{tab:scale_27b}
  \vskip 0.06in
  \small
  \renewcommand{\arraystretch}{1.14}
    \setlength{\tabcolsep}{11.5pt}
    \begin{tabular}{l cc cc c @{\hspace{14pt}}c}
      \toprule
      & \multicolumn{2}{c}{\textbf{Math}} & \multicolumn{2}{c}{\textbf{Code}} & \textbf{Chat} & \textbf{Overall} \\
      \cmidrule(lr){2-3}\cmidrule(lr){4-5}\cmidrule(lr){6-6}\cmidrule(l{14pt}){7-7}
      \textbf{Method} & GSM8K & MATH-500 & HumanEval & MBPP & MT-Bench & \textbf{Avg.} \\
      \midrule
      \rowcolor{subhdrbg}
      \multicolumn{7}{l}{\textit{Single-Request Serving ($c{=}1$)}} \\
      MTP (7)                & 1.88\sx\tsep 3.80 & 1.72\sx\tsep 3.42 & 1.65\sx\tsep 3.29 & 1.52\sx\tsep 3.03 & 1.42\sx\tsep 2.86 & 1.64\sx\tsep 3.28 \\
      DSpark                 & 2.70\sx\tsep 4.66 & 2.60\sx\tsep 4.34 & 2.47\sx\tsep 4.13 & 2.26\sx\tsep 3.77 & 1.98\sx\tsep 3.34 & 2.40\sx\tsep 4.05 \\
      DFlash 2               & 2.69\sx\tsep 4.71 & 2.58\sx\tsep 4.42 & 2.48\sx\tsep 4.25 & 2.35\sx\tsep 3.95 & 2.12\sx\tsep 3.56 & 2.44\sx\tsep 4.18 \\
      \rowcolor{dleapbg}
      \textbf{DLeap}         & \textbf{2.93\sx}\tsep 5.14 & \textbf{2.84\sx}\tsep 4.80 & \textbf{2.73\sx}\tsep 4.58 & \textbf{2.54\sx}\tsep 4.25 & \textbf{2.33\sx}\tsep 3.92 & \textbf{2.67\sx}\tsep 4.54 \\
      \midrule
      \rowcolor{subhdrbg}
      \multicolumn{7}{l}{\textit{Medium Concurrency ($c{=}32$)}} \\
      MTP (7)                & 1.57\sx\tsep 3.75 & 1.50\sx\tsep 3.42 & 1.48\sx\tsep 3.27 & 1.32\sx\tsep 3.02 & 1.23\sx\tsep 2.91 & 1.42\sx\tsep 3.27 \\
      DSpark                 & 2.06\sx\tsep 4.65 & 2.04\sx\tsep 4.32 & 1.95\sx\tsep 4.10 & 1.76\sx\tsep 3.76 & 1.52\sx\tsep 3.31 & 1.87\sx\tsep 4.03 \\
      DFlash 2               & 2.10\sx\tsep 4.73 & 2.14\sx\tsep 4.46 & 2.07\sx\tsep 4.29 & 1.88\sx\tsep 3.95 & 1.66\sx\tsep 3.58 & 1.97\sx\tsep 4.20 \\
      DLeap                  & 2.26\sx\tsep 5.14 & 2.24\sx\tsep 4.77 & 2.21\sx\tsep 4.55 & 1.96\sx\tsep 4.23 & 1.70\sx\tsep 3.93 & 2.07\sx\tsep 4.52 \\
      \addlinespace[2pt]
      \arrayrulecolor{black!20}\hline\arrayrulecolor{black}
      \addlinespace[2pt]
      DSpark$^\dagger$       & 2.18\sx\tsep 3.82 & 2.30\sx\tsep 3.56 & 2.16\sx\tsep 3.50 & 2.12\sx\tsep 3.22 & 1.68\sx\tsep 3.07 & 2.09\sx\tsep 3.43 \\
      \rowcolor{dleapbg}
      \textbf{DLeap$^\dagger$} & \textbf{2.30\sx}\tsep 4.16 & \textbf{2.33\sx}\tsep 3.70 & \textbf{2.31\sx}\tsep 3.67 & \textbf{2.22\sx}\tsep 3.39 & \textbf{1.87\sx}\tsep 3.37 & \textbf{2.21\sx}\tsep 3.66 \\
      \midrule
      \rowcolor{subhdrbg}
      \multicolumn{7}{l}{\textit{High Concurrency ($c{=}64$)}} \\
      MTP (7)                & 1.00\sx\tsep 3.78 & 0.98\sx\tsep 3.40 & 1.11\sx\tsep 3.30 & 0.85\sx\tsep 3.00 & 1.01\sx\tsep 2.87 & 0.99\sx\tsep 3.27 \\
      DSpark                 & 1.21\sx\tsep 4.61 & 1.23\sx\tsep 4.34 & 1.31\sx\tsep 4.09 & 1.05\sx\tsep 3.75 & 1.20\sx\tsep 3.35 & 1.20\sx\tsep 4.03 \\
      DFlash 2               & 1.25\sx\tsep 4.78 & 1.25\sx\tsep 4.45 & 1.40\sx\tsep 4.33 & 1.11\sx\tsep 3.95 & 1.31\sx\tsep 3.61 & 1.26\sx\tsep 4.22 \\
      DLeap                  & 1.31\sx\tsep 5.17 & 1.33\sx\tsep 4.76 & 1.54\sx\tsep 4.56 & 1.14\sx\tsep 4.23 & 1.38\sx\tsep 3.92 & 1.34\sx\tsep 4.53 \\
      \addlinespace[2pt]
      \arrayrulecolor{black!20}\hline\arrayrulecolor{black}
      \addlinespace[2pt]
      DSpark$^\dagger$       & 1.80\sx\tsep 3.93 & 1.71\sx\tsep 3.81 & 1.79\sx\tsep 3.62 & 1.54\sx\tsep 3.44 & 1.48\sx\tsep 3.07 & 1.66\sx\tsep 3.57 \\
      \rowcolor{dleapbg}
      \textbf{DLeap$^\dagger$} & \textbf{1.84\sx}\tsep 4.19 & \textbf{1.76\sx}\tsep 4.06 & \textbf{1.81\sx}\tsep 3.99 & \textbf{1.56\sx}\tsep 3.71 & \textbf{1.53\sx}\tsep 3.51 & \textbf{1.70\sx}\tsep 3.89 \\
      \bottomrule
    \end{tabular}
\end{table*}

\subsection{Low-Concurrency Results (Q1)}
\label{sec:exp_8b}

To answer \textbf{Q1}, we evaluate serving at concurrency $c{=}1$ on Qwen3-8B (\cref{tab:main_8b_c1}) and Qwen3.8-27B (\cref{tab:scale_27b,tab:long_ctx_27b}).

\paragraph{Block Size Scaling on Qwen3-8B.}
Across all nine benchmarks, both block sizes, and both temperatures in \cref{tab:main_8b_c1}, DLeap achieves the highest wall-clock speedup on every benchmark, and its advantage widens as the block size grows. On Block~8 ($N{=}7$), DLeap averages 4.12\sx{} speedup at $T{=}0$ and 3.84\sx{} at $T{=}1$, outperforming DFlash~2 by $+4.0\%$ and $+3.8\%$ and DSpark by $+6.2\%$ and $+3.8\%$. Scaling to Block~16 ($N{=}15$) exposes the limitations of lacking strong causality at deeper positions: under stochastic decoding ($T{=}1$), plain DFlash barely improves from 3.30\sx/4.31 on Block~8 to 3.36\sx/4.37 on Block~16, while DSpark's sequential Markov loop incurs linearly growing refinement latency (\cref{fig:drafter_latency}b) that limits its Block~16 speedup to 4.26\sx{} at $T{=}0$ and 3.97\sx{} at $T{=}1$. By contrast, DLeap's parallel conditional context retrieval sustains deeper acceptance at nearly constant drafting overhead, reaching 5.04\sx/6.80 at $T{=}0$ and 4.47\sx/5.99 at $T{=}1$, and peaking at 7.44\sx/10.60 on HumanEval. Consequently, DLeap's speedup lead on Block~16 expands to $+6.6\%$ ($T{=}0$) and $+7.5\%$ ($T{=}1$) over DFlash~2, $+18.3\%$ and $+12.6\%$ over DSpark, and $+18.9\%$ and $+33.0\%$ over DFlash.

\paragraph{Qwen3.8-27B (Block 8, Thinking).}
On the hybrid GDN + Full Attention target Qwen3.8-27B under \texttt{xhigh} thinking mode at $T{=}1.0$ (\cref{tab:scale_27b}, $c{=}1$), DLeap leads all five benchmarks with a mean speedup of 2.67\sx{} and accepted length $\tau{=}4.54$, outperforming official DFlash~2 by $+9.4\%$ in speedup and $+0.36$ in $\tau$, community DSpark by $+11.3\%$, and built-in MTP by $+62.8\%$.

\begin{table}[t]
  \centering
  \caption{Long-context reasoning and static coding-agent evaluation on Qwen3.8-27B (Block 8, \texttt{xhigh} thinking, $T{=}1.0$, $c{=}1$, H200). Each cell reports wall-clock speedup / mean accepted length $\tau$ across 30 prompts per benchmark (32K max output on AIME25, HMMT25, and LiveCodeBench; 8K--24K input prompts with 8K max output on SWE-Bench).}
  \label{tab:long_ctx_27b}
  \vskip 0.06in
  \renewcommand{\arraystretch}{1.14}
    \resizebox{\columnwidth}{!}{%
      \setlength{\tabcolsep}{3.5pt}
      \begin{tabular}{lcccc@{\hspace{7pt}}c}
        \toprule
        \textbf{Method} & AIME25 & HMMT25 & LCB & SWE-Bench & \textbf{Avg.} \\
        \midrule
        MTP (7)        & 1.57\sx\tsep 3.30 & 1.56\sx\tsep 3.23 & 1.45\sx\tsep 3.00 & 1.49\sx\tsep 3.13 & 1.52\sx\tsep 3.16 \\
        DSpark         & 2.27\sx\tsep 4.02 & 2.14\sx\tsep 3.81 & 1.99\sx\tsep 3.48 & 1.97\sx\tsep 3.52 & 2.09\sx\tsep 3.71 \\
        DFlash 2       & 2.35\sx\tsep 4.03 & 2.22\sx\tsep 3.83 & 2.08\sx\tsep 3.59 & 2.04\sx\tsep 3.59 & 2.17\sx\tsep 3.76 \\
        \rowcolor{dleapbg}
        \textbf{DLeap} & \textbf{2.55\sx}\tsep 4.40 & \textbf{2.43\sx}\tsep 4.17 & \textbf{2.29\sx}\tsep 3.90 & \textbf{2.23\sx}\tsep 3.92 & \textbf{2.37\sx}\tsep 4.10 \\
        \bottomrule
      \end{tabular}%
    }
\end{table}

\paragraph{Long-Context Generation.}
To test whether these gains hold over long output sequences and large prompt contexts, \cref{tab:long_ctx_27b} evaluates Qwen3.8-27B ($c{=}1$, \texttt{xhigh} thinking, $T{=}1.0$) on 32K-output reasoning tasks, namely AIME25, HMMT25, and LiveCodeBench, as well as repository patch generation on SWE-Bench with 8K--24K input tokens. DLeap leads all four benchmarks at 2.37\sx{} average speedup and $\tau{=}4.10$, outperforming official DFlash~2 by $+9.2\%$ in speedup and $+0.34$ in $\tau$, community DSpark by $+13.4\%$, and built-in MTP by $+55.9\%$. This result confirms that parallel conditional context retrieval remains effective across both long chain-of-thought reasoning and long-context code generation.

\subsection{High-Concurrency Serving and Calibration (Q2)}
\label{sec:exp_scale}

To answer \textbf{Q2}, we evaluate high-concurrency serving on Qwen3-8B (\cref{tab:high_c_8b}; full per-benchmark breakdown in \cref{tab:app_high_c_full}), Qwen3.8-27B (\cref{tab:scale_27b}), and the 196B MoE Step-3.7-Flash (\cref{tab:step37_moe}), followed by a controlled ablation over dynamic verification signals (\cref{tab:null_ablation}).

\begin{table}[t]
  \centering
  \caption{High-concurrency serving on Qwen3-8B (Block 16, 9-dataset mean, maximum concurrency $c \in \{32, 96\}$, H200): wall-clock speedup over AR. $^\dagger$Denotes dynamic verification.}
  \label{tab:high_c_8b}
  \vskip 0.06in
  \small
  \renewcommand{\arraystretch}{1.14}
    \setlength{\tabcolsep}{9.5pt}
    \begin{tabular}{l cc cc}
      \toprule
      & \multicolumn{2}{c}{\textbf{$c = 32$}} & \multicolumn{2}{c}{\textbf{$c = 96$}} \\
      \cmidrule(lr){2-3}\cmidrule(l){4-5}
      \textbf{Method} & $T{=}0$ & $T{=}1$ & $T{=}0$ & $T{=}1$ \\
      \midrule
      DFlash                   & 1.72\sx & 1.42\sx & 1.05\sx & 0.90\sx \\
      DSpark                   & 1.85\sx & 1.67\sx & 1.18\sx & 1.06\sx \\
      DFlash 2                 & 1.90\sx & 1.72\sx & 1.22\sx & 1.12\sx \\
      DLeap                    & 2.00\sx & 1.82\sx & 1.27\sx & 1.18\sx \\
      \addlinespace[2pt]
      \arrayrulecolor{black!20}\hline\arrayrulecolor{black}
      \addlinespace[2pt]
      DSpark$^\dagger$         & 2.24\sx & 2.01\sx & 1.49\sx & 1.40\sx \\
      \rowcolor{dleapbg}
      \textbf{DLeap$^\dagger$} & \textbf{2.34\sx} & \textbf{2.16\sx} & \textbf{1.55\sx} & \textbf{1.47\sx} \\
      \bottomrule
    \end{tabular}
\end{table}

\paragraph{High-Concurrency Throughput.}
On Qwen3-8B at $c{=}96$ (\cref{tab:high_c_8b}), fixed-length Block~16 drafting overloads target compute, pushing DFlash down to 0.90\sx{} average (0.41\sx{} on Alpaca at $T{=}1$). Enabling calibrated dynamic verification cuts verified drafts nearly in half ($15 \to 8.17 / 7.61$) while retaining over $95\%$ of accepted length ($6.80 \to 6.50$ and $6.04 \to 5.80$), lifting mean speedup by $+22.0\%$ ($T{=}0$) and $+24.6\%$ ($T{=}1$) over fixed-length DLeap and outperforming DSpark's dedicated confidence head (2.34\sx/2.16\sx{} at $c{=}32$ and 1.55\sx/1.47\sx{} at $c{=}96$). On Qwen3.8-27B (\cref{tab:scale_27b}), DLeap with dynamic verification wins 5/5 benchmarks at both $c{=}32$ (2.21\sx{}, $+6.8\%$ vs.\ fixed-length, $+5.7\%$ vs.\ DSpark with dynamic verification) and $c{=}64$ (1.70\sx{}, $+26.9\%$ vs.\ fixed-length, $+34.9\%$ vs.\ DFlash~2), whereas native MTP degrades to 0.99\sx{} at $c{=}64$.

\begin{table*}[t]
  \centering
  \caption{High-concurrency serving on the 196B-total / 11B-active sparse MoE Step-3.7-Flash (draft length $N{=}5$, $c{=}64$, 8$\times$H200 TP8 in vLLM with unified Full CUDA Graph and lossless probabilistic sampling at $T{=}1.0, \text{top\_p}{=}0.95$). Each benchmark cell reports wall-clock speedup / mean accepted length $\tau$; Avg.\ reports the 7-benchmark mean and Tok/s reports aggregate output throughput. \textbf{Bold} marks the best speedup and throughput.}
  \label{tab:step37_moe}
  \vskip 0.06in
  \renewcommand{\arraystretch}{1.14}
    \resizebox{\textwidth}{!}{%
      \setlength{\tabcolsep}{4.5pt}
      \begin{tabular}{l ccc ccc c @{\hspace{9pt}}cr}
        \toprule
        & \multicolumn{3}{c}{\textbf{Math}} & \multicolumn{3}{c}{\textbf{Code}} & \textbf{Chat} & \multicolumn{2}{c}{\textbf{Overall}} \\
        \cmidrule(lr){2-4}\cmidrule(lr){5-7}\cmidrule(lr){8-8}\cmidrule(l{9pt}){9-10}
        \textbf{Method} & GSM8K & MATH & AIME25 & HumEval & MBPP & LCB & MT-Bench & \textbf{Avg.} & \textbf{Tok/s} \\
        \midrule
        \rowcolor{subhdrbg}
        \multicolumn{10}{l}{\textit{Greedy Decoding ($T{=}0$)}} \\
        AR             & 1.00\sx\tsep 1.00 & 1.00\sx\tsep 1.00 & 1.00\sx\tsep 1.00 & 1.00\sx\tsep 1.00 & 1.00\sx\tsep 1.00 & 1.00\sx\tsep 1.00 & 1.00\sx\tsep 1.00 & 1.00\sx\tsep 1.00 & 4,167.2 \\
        MTP5           & 2.16\sx\tsep 3.74 & 2.05\sx\tsep 3.47 & 1.94\sx\tsep 3.35 & 2.19\sx\tsep 3.70 & 2.02\sx\tsep 3.55 & 1.79\sx\tsep 3.23 & 1.83\sx\tsep 3.12 & 2.00\sx\tsep 3.45 & 8,205.3 \\
        DSpark         & 2.28\sx\tsep 4.29 & 2.13\sx\tsep 4.11 & 2.25\sx\tsep 3.95 & 2.41\sx\tsep 4.28 & 2.34\sx\tsep 4.17 & 1.92\sx\tsep 3.77 & 1.94\sx\tsep 3.49 & 2.18\sx\tsep 4.01 & 9,024.9 \\
        \rowcolor{dleapbg}
        \textbf{DLeap} & \textbf{2.39\sx}\tsep 4.38 & \textbf{2.25\sx}\tsep 4.26 & \textbf{2.28\sx}\tsep 4.02 & \textbf{2.50\sx}\tsep 4.39 & \textbf{2.38\sx}\tsep 4.31 & \textbf{2.06\sx}\tsep 3.84 & \textbf{1.99\sx}\tsep 3.64 & \textbf{2.26\sx}\tsep 4.12 & \textbf{9,273.2} \\
        \midrule
        \rowcolor{subhdrbg}
        \multicolumn{10}{l}{\textit{Stochastic Decoding ($T{=}1.0$, $\text{top\_p}{=}0.95$)}} \\
        AR             & 1.00\sx\tsep 1.00 & 1.00\sx\tsep 1.00 & 1.00\sx\tsep 1.00 & 1.00\sx\tsep 1.00 & 1.00\sx\tsep 1.00 & 1.00\sx\tsep 1.00 & 1.00\sx\tsep 1.00 & 1.00\sx\tsep 1.00 & 4,203.2 \\
        MTP5           & 1.65\sx\tsep 3.68 & 1.68\sx\tsep 3.41 & 1.69\sx\tsep 3.09 & 1.86\sx\tsep 3.46 & 1.71\sx\tsep 3.38 & 1.76\sx\tsep 3.18 & 1.55\sx\tsep 2.87 & 1.70\sx\tsep 3.30 & 7,100.8 \\
        DSpark         & 1.51\sx\tsep 4.13 & 1.90\sx\tsep 3.94 & \textbf{1.86\sx}\tsep 3.67 & 2.05\sx\tsep 3.90 & 1.93\sx\tsep 3.81 & 1.96\sx\tsep 3.74 & 1.74\sx\tsep 3.28 & 1.85\sx\tsep 3.78 & 7,679.9 \\
        \rowcolor{dleapbg}
        \textbf{DLeap} & \textbf{1.74\sx}\tsep 4.26 & \textbf{1.98\sx}\tsep 4.00 & \textbf{1.86\sx}\tsep 3.72 & \textbf{2.11\sx}\tsep 4.00 & \textbf{1.98\sx}\tsep 3.95 & \textbf{2.10\sx}\tsep 3.75 & \textbf{1.79\sx}\tsep 3.42 & \textbf{1.94\sx}\tsep 3.87 & \textbf{8,049.6} \\
        \bottomrule
      \end{tabular}%
    }
\end{table*}

\paragraph{Large-Scale Sparse MoE Serving (Step-3.7-Flash).}
\cref{tab:step37_moe} evaluates DLeap (without local convolutions) against built-in MTP5 and a DSpark drafter trained with the same recipe at draft length $N{=}5$ on the 196B-total / 11B-active MoE target Step-3.7-Flash across seven benchmarks under high-concurrency serving ($c{=}64$, 8$\times$H200 TP8). Under stochastic decoding ($T{=}1.0$), DLeap matches or outperforms all baselines on all 7/7 benchmarks in both accepted length (averaging $\tau{=}3.87$, $+0.09$ over DSpark's $3.78$ and $+0.57$ over MTP5's $3.30$) and wall-clock speedup (up to $2.11\sx$ on HumanEval and $2.10\sx$ on LiveCodeBench), reaching $8{,}049.6$ tok/s ($1.92\sx$ overall and $1.94\sx$ 7-benchmark mean over AR) and outperforming MTP5 ($7{,}100.8$ tok/s) by $+13.4\%$ and DSpark ($7{,}679.9$ tok/s) by $+4.8\%$. Under greedy decoding ($T{=}0$), DLeap likewise leads all 7/7 benchmarks in both wall-clock speedup and accepted length ($\tau{=}4.12$ vs.\ $4.01$ for DSpark and $3.45$ for MTP5), delivering the highest overall throughput at $9{,}273.2$ tok/s ($2.23\sx$ overall / $2.26\sx$ 7-benchmark mean, $+13.0\%$ over MTP5 and $+2.8\%$ over DSpark, reaching $2.50\sx$ on HumanEval).

\begin{table}[t]
  \centering
  \caption{Dynamic verification signal ablation on frozen Qwen3-8B DLeap ($N{=}15$). Offline metrics report 3-domain means across GSM8K, LiveCodeBench, and MT-Bench for per-position AUROC, per-round accepted length $R^2$, and mean absolute length bias (\cref{tab:dleap_4signals_detail}); serving reports single H200 $c{=}96$ aggregate output throughput across all nine benchmarks at $T{=}0 / T{=}1$. $^\dagger$Fits scalar temperatures on an external calibration set per decoding temperature, whereas Null Candidate uses a single probe without a calibration set.}
  \label{tab:null_ablation}
  \vskip 0.06in
  \renewcommand{\arraystretch}{1.14}
    \resizebox{\columnwidth}{!}{%
      \setlength{\tabcolsep}{3.2pt}
      \begin{tabular}{lcccc}
        \toprule
        \textbf{Verification Signal} & \textbf{AUROC}\,$\uparrow$ & \textbf{$R^2$}\,$\uparrow$ & \textbf{Bias}\,$\downarrow$ & \textbf{$c{=}96$ Tok/s} \\
        \midrule
        Fixed-Length ($n_r{=}15$, ref.)       & --             & --             & --             & 8.76K\tsep 7.80K \\
        \addlinespace[2pt]
        \arrayrulecolor{black!20}\hline\arrayrulecolor{black}
        \addlinespace[2pt]
        Confidence Head                       & 0.823          & 0.498          & \textbf{0.029} & 11.96K\tsep 11.18K \\
        CRL Prob.\ ($\max \tilde{q}_k$)       & \textbf{0.916} & 0.595          & 0.140          & 12.12K\tsep 11.09K \\
        CRL Prob.\ + Temp.\ Scaling$^\dagger$ & \textbf{0.916} & 0.602          & 0.120          & 12.16K\tsep 11.29K \\
        \rowcolor{dleapbg}
        \textbf{CRL Prob.\ + Null (Ours)}     & 0.912          & \textbf{0.616} & 0.041          & \textbf{12.28K}\tsep\textbf{11.45K} \\
        \bottomrule
      \end{tabular}%
    }
\end{table}

\paragraph{Dynamic Verification Signal Ablation.}
\cref{tab:null_ablation} isolates the acceptance signal on a frozen Qwen3-8B DLeap drafter ($N{=}15$), keeping the recall backbone, CRL weights, and the \cref{eq:global_top_b} scheduler fixed across all methods (\cref{sec:head_vs_self}). First, CRL's own top conditional probability $\max_{b \in \mathcal{C}_k} \tilde{q}_k(b \mid d_{k-1})$ already achieves $0.916$ per-position AUROC and captures most of the serving gain over fixed-length drafting, rising from 8.76K/7.80K to 12.12K/11.09K tok/s at $c{=}96$. In contrast, a separate confidence head trained on the same data and CRL states reduces mean bias to $0.029$ through direct acceptance supervision, but discarding CRL's conditional distribution over $\mathcal{C}_k$ drops AUROC to $0.823$ and per-round $R^2$ to $0.498$, trailing Null Candidate at both temperatures (11.96K/11.18K vs.\ 12.28K/11.45K tok/s). Second, augmenting $\max \tilde{q}_k$ with the Null Candidate probe preserves high discrimination ($0.912$ AUROC), cuts cross-domain length bias by $3.4\sx$ from $0.140$ to $0.041$, and achieves the highest per-round $R^2$ ($0.616$). Without any external calibration set or retuning across temperatures, Null Candidate delivers the highest 9-benchmark aggregate throughput at both $T{=}0$ and $T{=}1$, outperforming the dedicated confidence head, uncalibrated scores, and temperature scaling.

%% file: sections/06_analysis.tex
\section{Analysis}
\label{sec:analysis}

\subsection{Retrieval Mechanism (Q3)}
\label{sec:dissociation}

To answer \textbf{Q3}, we test two direct predictions of the retrieval view: \inlinenum{i} deliberately weakening backbone next-token prediction in favor of top-$K$ candidate recall should improve end-to-end drafting, and \inlinenum{ii} CRL's refinement gains should come primarily from re-querying context KV rather than intra-block interactions.

\begin{figure}[t]
  \centering
  \includegraphics[width=\columnwidth]{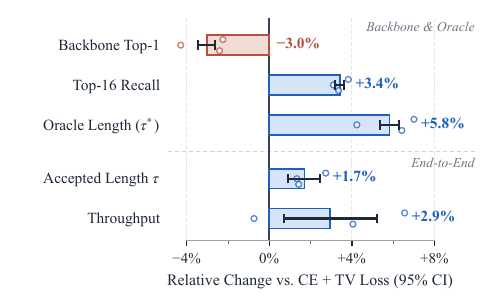}
  \caption{Backbone vs.\ end-to-end impact of \emph{Role-Aligned Loss} against the acceptance-oriented CE$+$TV loss ($\alpha_{\mathrm{ce}}{=}0.1, \alpha_{\mathrm{tv}}{=}0.9$) across GSM8K, LiveCodeBench, and MT-Bench ($N{=}15$, $10{,}000\times$ sequence-paired bootstrap 95\% CIs; faint dots show individual benchmarks; per-position curves in \cref{fig:obs_motivation}b). Lowering backbone top-1 accuracy ($-3.0\%$) raises top-16 candidate recall ($+3.4\%$) and oracle accepted length $\tau^*$ (longest contiguous prefix covered by the top-16 candidate pools, $+5.8\%$), translating into overall gains in mean accepted length ($T{=}0$) and vLLM throughput ($T{=}1$).}
  \label{fig:ral_dissoc}
\end{figure}

\begin{figure*}[t]
  \centering
  \includegraphics[width=\textwidth]{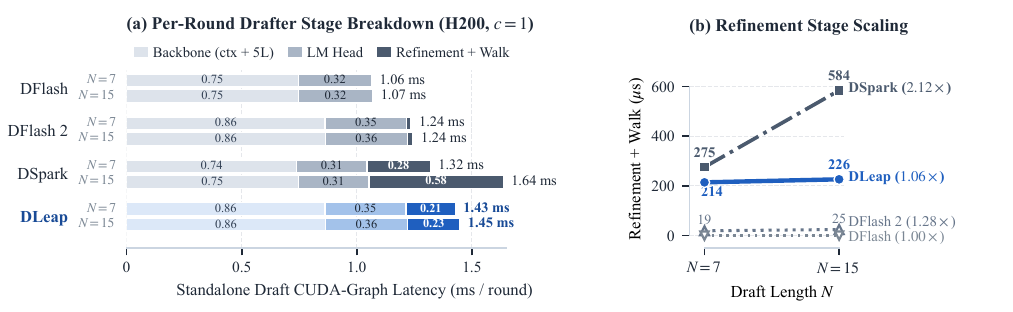}
  \caption{Standalone drafter CUDA-Graph forward latency on NVIDIA H200 (Qwen3-8B target, $c{=}1$, median of $7{\times}200$ CUDA event replays). \textbf{(a)} All four block-parallel drafters share a 5-layer backbone bound by HBM weight bandwidth ($0.74\text{--}0.86$~ms) and a single-pass LM head ($0.31\text{--}0.36$~ms), leaving DLeap's total drafting time nearly flat at $1.43 \to 1.45$~ms across $N \in \{7, 15\}$. \textbf{(b)} Isolating the refinement module alone, doubling the draft length from $N{=}7$ to $N{=}15$ ($25 \to 57$ CRL queries) leaves parallel refinement in DFlash~2 ($19 \to 25\,\mu\mathrm{s}$, $1.28\sx$) and DLeap ($214 \to 226\,\mu\mathrm{s}$, $1.06\sx$) nearly flat, whereas DSpark's sequential Markov loop doubles ($275 \to 584\,\mu\mathrm{s}$, $2.12\sx$).}
  \label{fig:drafter_latency}
\end{figure*}

\paragraph{Effect of Role-Aligned Loss.}
Under the imitation view, making the parallel backbone a worse next-token predictor should degrade speculative decoding. Under the retrieval view, it need not: the backbone's role is to keep valid continuations reachable inside $\mathcal{C}_k$ for CRL to query. Under a controlled 2-epoch ablation setup trained on around 800K prompts sampled from Nemotron Post-Training Dataset V2~\cite{misc'25:NemotronPostTrainingV2} with responses regenerated by Qwen3-8B (\cref{app:conv_ablation}) holding architecture ($K{=}16, K_a{=}4$) fixed, swapping only the backbone objective from the acceptance-oriented CE$+$TV loss, $\alpha_{\mathrm{ce}}\mathcal{L}_{\mathrm{ce}} + \alpha_{\mathrm{tv}}\mathcal{L}_{\mathrm{tv}}$ with $\mathcal{L}_{\mathrm{ce}} = -\sum_{k=1}^{N} w_k \log \bar{q}_k(g_k)$, $\mathcal{L}_{\mathrm{tv}} = \sum_{k=1}^{N} w_k \|\bar{q}_k - p_k\|_1$, and $(\alpha_{\mathrm{ce}}, \alpha_{\mathrm{tv}}) = (0.1, 0.9)$ following DSpark~\cite{misc'26:DSpark}, to Role-Aligned Loss (\cref{fig:obs_motivation}b and \cref{fig:ral_dissoc}), teacher-forced evaluation on identical anchors reveals a clean dissociation: backbone top-1 accuracy \emph{falls} to $0.970\sx$ ($95\%$ CI $[0.966, 0.974]$, dropping to $0.891\sx$ at position~15), whereas top-16 candidate recall \emph{rises} to $1.034\sx$ ($[1.032, 1.036]$), lifting the oracle accepted length $\tau^*$, defined as the longest contiguous prefix covered by the top-16 candidate pools, to $1.058\sx$. Despite the weaker token predictor, deployed accepted length improves at $T{=}0$ ($1.017\sx$, $[1.009, 1.025]$) and under $T{=}1$ vLLM serving ($1.029\sx$ in both $\tau$ and tok/s).

\paragraph{Context vs.\ Block Attention.}
\label{sec:context_masking}
To verify directly that CRL's gain stems from re-querying context KV rather than local intra-block interactions, we evaluate the same pair of ablation checkpoints by measuring attention mass allocation and performing inference-time attention masking without retraining on CRL's refinement queries across GSM8K, LiveCodeBench, and MT-Bench ($N{=}15$, $128$ prompts each, $10{,}000\times$ sequence-paired bootstrap $95\%$ CIs). Across all active refinement queries (32-head mean), $63.3\%$ (DLeap) and $66.4\%$ (DLeap w/o Role-Aligned Loss) of attention mass lands on the cached \emph{context KV}, increasing monotonically with depth from $59.9\% / 66.2\%$ at position~1 to $68.9\% / 69.0\%$ at position~15.

\begin{table}[t]
  \centering
  \caption{Inference-time CRL attention masking on Qwen3-8B. Blocking context KV degrades accepted length sharply, whereas blocking the entire draft block has minimal effect. \textbf{Bold} marks the largest degradation in each group.}
  \label{tab:crl_masking}
  \vskip 0.08in
  \renewcommand{\arraystretch}{1.15}
  \resizebox{\columnwidth}{!}{%
      \setlength{\tabcolsep}{3.5pt}
      \begin{tabular}{@{}lccccl@{}}
        \toprule
        CRL Attention View & GSM8K & LCB & MT-B & Avg.\ & vs.\ Full (95\% CI) \\
        \midrule
        DLeap (Full)           & 6.472 & 5.725 & 3.802 & 5.333 & 1.000\sx \\
        \quad Mask future positions & 6.425 & 5.700 & 3.782 & 5.303 & 0.994\sx\,[0.991, 0.997] \\
        \quad Mask entire block& 6.301 & 5.605 & 3.727 & 5.211 & 0.977\sx\,[0.973, 0.981] \\
        \quad \textbf{Mask context KV} & 6.177 & 5.305 & 3.652 & 5.044 & \textbf{0.946\sx}\,[0.940, 0.952] \\
        \midrule
        DLeap w/o Role-Aligned Loss & 6.381 & 5.650 & 3.701 & 5.244 & 1.000\sx \\
        \quad Mask future positions & 6.338 & 5.607 & 3.685 & 5.210 & 0.994\sx\,[0.991, 0.996] \\
        \quad Mask entire block& 6.287 & 5.571 & 3.664 & 5.174 & 0.987\sx\,[0.983, 0.990] \\
        \quad \textbf{Mask context KV} & 5.566 & 4.945 & 3.435 & 4.649 & \textbf{0.887\sx}\,[0.880, 0.893] \\
        \bottomrule
      \end{tabular}%
    }
\end{table}

\cref{tab:crl_masking} confirms the asymmetry: masking out the \emph{entire} draft block, leaving CRL to attend strictly to context KV, reduces accepted length by only $1.3\%$--$2.3\%$ ($0.987\sx$ without Role-Aligned Loss and $0.977\sx$ with Role-Aligned Loss), and masking future draft positions costs only $0.6\%$ ($0.994\sx$). By contrast, masking context KV drops accepted length to $0.946\sx$ and $0.887\sx$, leaving position~1 virtually untouched while cutting survival at deep positions sharply (e.g., GSM8K position~15 survival drops from $0.095$ to $0.050$). These diagnostics directly validate that CRL operates primarily by re-querying context KV conditioned on the realized predecessor.

\subsection{Drafter Latency Scaling (Q3)}
\label{sec:latency_breakdown}

Continuing \textbf{Q3}, we verify that parallel refinement keeps drafting latency nearly flat as draft length grows by isolating per-stage GPU latency inside vLLM's captured draft CUDA Graph (\cref{fig:drafter_latency}). Across $N \in \{7, 15\}$, both the 5-layer recall backbone ($746\,\mu\mathrm{s}$, or $864\,\mu\mathrm{s}$ with 2-tap conv) and single-pass top-$K$ LM head ($353 \to 358\,\mu\mathrm{s}$) change by $<\!1.5\%$, confirming that parallel drafting at $c{=}1$ is bound by HBM weight bandwidth. Crucially, doubling the draft length from $N{=}7$ to $N{=}15$ expands CRL's batch from $25$ to $57$ conditional queries yet increases combined refinement and walk latency by only $+12\,\mu\mathrm{s}$ ($214 \to 226\,\mu\mathrm{s}$, $1.06\sx$), keeping DLeap's total draft latency flat at $1.43 \to 1.45$~ms. In contrast, DSpark's sequential Markov loop scales linearly with $N$ ($275 \to 584\,\mu\mathrm{s}$, $2.12\sx$, \cref{fig:drafter_latency}b), pushing its total draft time from $1.32$ to $1.64$~ms and eroding its Block~16 speedup. Sweeping the inference-time predecessor count $K_a \in \{4, 8, 12, 16\}$ varies throughput by at most $\pm 1.1\%$ (\cref{sec:ka_sensitivity}), confirming that $K_a{=}4$ already captures nearly all achievable speedup. A controlled comparison against DFly2's sequential intra-block correction module~\cite{arxiv'26:DFly2}, covering per-stage latency, accepted length, and target scale regimes, is provided in \cref{app:dfly2_ablation}.

%% file: sections/07_related_conclusion.tex
\section{Related Work}
\label{sec:related}

\paragraph{Parallel Drafters and Intra-Block Dependencies.}
To overcome the sequential latency of autoregressive drafters~\cite{ICML'24:Gloeckle,NeurIPS'25:EAGLE-3}, early diffusion drafters~\cite{NAACL'25:SpecDiffusion,MLSys'26:SpecDiff2,ACL'26:DiffuSpec} and block-parallel drafters such as DFlash~\cite{ICML'26:DFlash} and DFlare~\cite{EMNLP'26:DFlare} predict an entire block in parallel via target feature and KV injection, while KVShot~\cite{arxiv'26:KVShot} and H-Spec~\cite{arxiv'26:H-Spec} study drafter KV caching and cache-free parallel designs. Subsequent work restores intra-block dependencies via sequential Markov, MLP, or recurrent heads~\cite{misc'26:DSpark,EMNLP'26:Domino,arxiv'26:AngelSpec,arxiv'26:DLite,arxiv'26:DNeo}, belief injection in token space~\cite{arxiv'26:DSpine}, iterative self-refinement and foresight drafting~\cite{arxiv'26:JetSpec++}, or parallel pairwise/lattice selectors over top-$K$ candidates~\cite{misc'26:DFlash2,arxiv'26:LiLiCorr,arxiv'26:DCOCO}. Most recently, DFly2~\cite{arxiv'26:DFly2} shares sparse target KV and index selections for long contexts, adding a sequential intra-block correction that attends to the context at each position over short blocks ($N{=}5$). DLeap is significantly different by executing global re-querying over both the context and the draft block \emph{in parallel} via CRL across all positions and top-$K_a$ predecessors, scaling to long blocks ($N{=}15$).

\paragraph{Load-Aware Dynamic Verification.}
Tree-structured verification~\cite{ASPLOS'24:SpecInfer,NeurIPS'24:Sequoia,ICML'24:Medusa}, recently extended to block-parallel drafters by DDTree~\cite{arxiv'26:DDTree} and JetSpec~\cite{arxiv'26:JetSpec}, boosts low-concurrency acceptance at the cost of custom tree attention kernels and larger verification budgets. Conversely, adaptive draft length and confidence-based chain truncation~\cite{arxiv'24:AdaEAGLE,COLM'25:SpecDecPP,arxiv'25:FailFastWinBig,misc'26:DSpark,ICLR'27:AdaFlash,arxiv'26:DScale,arxiv'26:ForeSpark,arxiv'26:Long} prevent compute overload at high concurrency while preserving standard causal verification. Rather than training separate auxiliary confidence or length heads, our lightweight Null Candidate probe directly calibrates CRL's own re-ranking probabilities for recall misses, integrating directly with standard dynamic verification schedulers without external calibration sets. Orthogonally, speculative distillation~\cite{ICLR'25:SpecKD,arxiv'26:Draft-OPD,arxiv'26:MDraft} and online draft adaptation~\cite{arxiv'26:SpecTrain}, including OSD~\cite{ICML'24:OSD}, OnlineSPEC~\cite{ICML'26:OnlineSPEC}, and AdaFlash~\cite{ICLR'27:AdaFlash}, improve draft alignment during offline or online training and are complementary to our parallel drafter. For a comprehensive summary of speculative decoding and, more broadly, parallel decoding, we refer readers to a recent survey~\cite{preprints'26:ParallelDecodingSurvey}.

\section{Conclusion}
\label{sec:conclusion}

We reframed speculative drafting as neural state retrieval rather than miniature language modeling and introduced \textbf{DLeap}. Aligning training and inference with a classical three-stage retrieval pipeline (broad candidate recall trained with Role-Aligned Loss, single-pass parallel conditional querying via CRL, and calibrated dynamic verification for high-concurrency serving) yields substantial lossless speedups across dense GQA, hybrid GDN + Full Attention reasoning, and large-scale 196B MoE targets, while keeping both training and production serving self-contained and simple.

\paragraph{Limitations and Future Work.}
DLeap makes three deliberate trade-offs that point to promising extensions. First, to keep conditional context attention strictly parallel, CRL conditions only on the immediate predecessor $d_{k-1} \in \mathcal{P}_k$ and restricts $T{>}0$ sampling to the top-$K$ pool $\mathcal{C}_k$, leaving a small gap in accepted length below sequential refinement over the full prefix under high-entropy decoding; extending CRL to lightweight multi-step or tree-structured parallel refinement is a natural next step. Second, our dynamic verification scheduler adapts the verified prefix length $n_r$ while still executing a full $N$-position drafting pass each round; jointly adapting draft length or skipping drafting under extreme concurrency on low-acceptance workloads~\cite{arxiv'26:ForeSpark} can further reduce residual overhead. Finally, because CRL reuses the backbone's cached context KV, ultra-long contexts still face a trade-off between full-context KV bandwidth and sliding-window reach, motivating integration with sparse target KV and index sharing~\cite{arxiv'26:DFly2}.

%% file: sections/08_appendix.tex
\section{Inference Algorithm and Losslessness Proofs}
\label{app:lossless}

\subsection{DLeap Inference Algorithm ($T{=}0$ and $T{>}0$)}
\label{app:algorithm}

\cref{alg:dleap_draft} details the core DLeap drafting pass (parallel candidate recall, batched CRL refinement, and lightweight table walk for both $T{=}0$ and $T{>}0$), while \cref{alg:dleap_verify} specifies concurrency-aware dynamic truncation and exact target verification. All operations in \cref{alg:dleap_draft} have static tensor shapes and zero host-device synchronizations, allowing the entire draft step to be captured into a single vLLM CUDA Graph.

\begin{algorithm}[htbp]
\caption{DLeap Parallel Drafting with CRL ($T{=}0$ and $T{>}0$)}
\label{alg:dleap_draft}
\begin{algorithmic}[1]
  \STATE {\bfseries Input:} Verified anchor $y_0$, $L$-layer recall backbone + CRL + Null Candidate probe $(w_{\mathrm{null}}, \beta_{1:N})$, block horizon $N$, candidate pool size $K$, predecessor fan-out $K_a$, temperature $T \ge 0$.
  \STATE {\bfseries Output:} Draft tokens $d_{1:N}$, calibrated confidences $\hat{q}_{1:N}$, and (if $T{>}0$) sparse proposals $q_{1:N}$.
  \STATE {\bfseries Stage 1: Parallel Candidate Recall (1 backbone pass)}
  \STATE Run $L$-layer backbone on $[y_0, \texttt{MASK}, \dots, \texttt{MASK}]$ to obtain pre-norm states $h_{1:N}^L$, marginal logits $\ell_{1:N}$, and last-layer KV cache $(K^{(L)}, V^{(L)})$.
  \STATE Form $\mathcal{C}_k \gets \mathrm{TopK}(\ell_k, K)$, $\mathcal{P}_1 \gets \{y_0\}$, and $\mathcal{P}_k \gets \mathrm{TopK}(\ell_{k-1}, K_a)$ for $k \ge 2$.
  \STATE {\bfseries Stage 2: Parallel Conditional Refinement (1 batched CRL pass)}
  \STATE In one batched pass over all $Q_{\mathrm{tot}} = 1 + (N{-}1)K_a$ pairs $(k, a)$ with $a \in \mathcal{P}_k$:
  \STATE \quad Compute $x_k(a)$ via \cref{eq:crl_refine} with read-only attention over $(K^{(L)}, V^{(L)})$.
  \STATE \quad Compute $S_k(a, b) \gets x_k(a)^\top W_{\mathrm{out}}[b]$ ($\forall b \in \mathcal{C}_k$) and $\delta_k(a) \gets x_k(a)^\top w_{\mathrm{null}} + \beta_k$.
  \STATE {\bfseries Stage 3: Lightweight Sequential Table Walk}
  \STATE $d_0 \gets y_0$
  \FOR{$k = 1$ {\bfseries to} $N$}
    \IF{$d_{k-1} \in \mathcal{P}_k$}
      \STATE $s_k(b) \gets S_k(d_{k-1}, b)$ for $b \in \mathcal{C}_k$;\quad $\delta_k \gets \delta_k(d_{k-1})$
    \ELSE
      \STATE $s_k(b) \gets \ell_k(b)$ for $b \in \mathcal{C}_k$;\quad $\delta_k \gets 0$ \hfill $\triangleright$ conservative fallback
    \ENDIF
    \STATE $\tilde{q}_k(b) \gets \mathrm{softmax}_{b \in \mathcal{C}_k}(s_k(b))$;\quad $\hat{q}_k \gets (1 - \sigma(\delta_k)) \cdot \max_{b \in \mathcal{C}_k} \tilde{q}_k(b)$ \hfill $\triangleright$ \cref{eq:calibrated_prob}
    \IF{$T = 0$}
      \STATE $d_k \gets \arg\max_{b \in \mathcal{C}_k} s_k(b)$
    \ELSE
      \STATE Set $q_k(v \mid d_{k-1}) \gets \mathrm{softmax}_{b \in \mathcal{C}_k}(s_k(b)/T)[v]$ for $v \in \mathcal{C}_k$, and $0$ for $v \notin \mathcal{C}_k$.
      \STATE Sample $d_k \sim q_k(\cdot \mid d_{k-1})$ and cache $q_k(\cdot \mid d_{k-1})$.
    \ENDIF
  \ENDFOR
\end{algorithmic}
\end{algorithm}

\begin{algorithm}[!ht]
\caption{Concurrency-Aware Dynamic Verification ($T{=}0$ and $T{>}0$)}
\label{alg:dleap_verify}
\begin{algorithmic}[1]
  \STATE {\bfseries Input:} Active batch of $c$ requests with anchors $\{y_{r,0}\}$, drafts $\{d_{r,1:N}\}$, confidences $\{\hat{q}_{r,1:N}\}$, and (if $T{>}0$) sparse proposals $\{q_{r,1:N}\}$ from \cref{alg:dleap_draft}; prior-step survival scores $\{\hat{S}^{(t-1)}_{r,1:N}\}$; target model $\mathcal{M}_p$; temperature $T \ge 0$; dynamic verification flag.
  \IF{dynamic verification enabled}
    \STATE Select global budget $B^*$ from $\{\hat{S}^{(t-1)}_{r,1:N}\}$ via \cref{eq:global_top_b}.
    \STATE Compute $\hat{S}_{r,i} \gets \prod_{k=1}^i \hat{q}_{r,k}$ for all $r, i$; admit the global $\mathrm{Top\text{-}}B^*$ positions (ties broken by ascending $r$, then ascending $i$) to obtain prefix lengths $n_r \in [0, N]$.
  \ELSE
    \STATE $n_r \gets N$ for all $r \in \{1,\dots,c\}$.
  \ENDIF
  \STATE Run target $\mathcal{M}_p$ in parallel on $[y_{r,0}, d_{r,1:n_r}]$ to obtain distributions $p_{r,1}, \dots, p_{r,n_r+1}$ over $\mathcal{V}$.
  \FOR{$r = 1$ {\bfseries to} $c$ (in parallel)}
    \IF{$T = 0$}
      \STATE Accept longest prefix $m \le n_r$ with $d_{r,k} = \arg\max_{v \in \mathcal{V}} p_{r,k}(v)$ for all $k \le m$; emit $d_{r,1:m}$ and $y_{r,m+1} \gets \arg\max_{v \in \mathcal{V}} p_{r,m+1}(v)$.
    \ELSE
      \STATE Accept each $d_{r,k}$ ($k{=}1,\dots,n_r$) sequentially with prob.\ $\min\!\big(1,\, p_{r,k}(d_{r,k}) / q_{r,k}(d_{r,k} \mid d_{r,k-1})\big)$.
      \STATE At first rejection $k$, sample $y_{r,k} \sim \mathrm{norm}\!\big(\max(0,\, p_{r,k} - q_{r,k}(\cdot \mid d_{r,k-1}))\big)$ and emit $d_{r,1:k-1}, y_{r,k}$.
      \STATE If all $n_r$ tokens are accepted, sample bonus token $y_{r,n_r+1} \sim p_{r,n_r+1}$ and emit $d_{r,1:n_r}, y_{r,n_r+1}$.
    \ENDIF
  \ENDFOR
\end{algorithmic}
\end{algorithm}

\subsection{Losslessness Proofs}
\label{app:lossless_proofs}

A key structural feature of DLeap is that CRL restricts its conditional proposal distribution $q_k(\cdot \mid d_{k-1})$ strictly to the top-$K$ recalled candidate pool $\mathcal{C}_k \subset \mathcal{V}$ (assigning zero probability mass to all $v \notin \mathcal{C}_k$) and falls back to the backbone logits $\ell_k$ whenever $d_{k-1} \notin \mathcal{P}_k$. We prove below that despite sparse top-$K$ support and conditional fallback, DLeap's output distribution is strictly identical to autoregressive decoding from the target model $\mathcal{M}_p$ at both $T{=}0$ and $T{>}0$.

\begin{theorem}[Exact Losslessness of DLeap with Sparse Top-$K$ CRL Proposals]
\label{thm:dleap_lossless}
Let $\mathcal{M}_p$ be an autoregressive target model with next-token distributions $p_k(\cdot) = \mathcal{M}_p(\cdot \mid y_{\le 0}, y_{1:k-1})$ over vocabulary $\mathcal{V}$, where $y_{\le 0}$ denotes the committed prefix ending at anchor token $y_0$, and let $d_{1:n}$ ($n \in [0, N]$ fixed) be generated by \cref{alg:dleap_draft} with sparse candidate pool proposals $q_k(\cdot \mid d_{k-1})$ supported on $\mathcal{C}_k \subset \mathcal{V}$ (with fallback to $\ell_k$ when $d_{k-1} \notin \mathcal{P}_k$). Under verification in \cref{alg:dleap_verify}, for every position $k \in \{1,\dots,n{+}1\}$ reached within a round (i.e., when no rejection occurs before position $k$), the emitted token $y_k$ satisfies
\begin{equation*}
  \Pr\big(y_k = v \;\big|\; \mathcal{H}_{k-1},\, \text{reach } k\big) \;=\; p_k(v), \qquad \forall\, v \in \mathcal{V},
\end{equation*}
where $\mathcal{H}_{k-1} = (y_{\le 0}, y_{1:k-1})$. Consequently, iterating across rounds produces sequences with the exact same joint distribution as autoregressive decoding from $\mathcal{M}_p$ for both $T{=}0$ and $T{>}0$.
\end{theorem}
\begin{proof}
We establish per-position conditional exactness given $\mathcal{H}_{k-1} = (y_{\le 0}, y_{1:k-1})$ and the event $\{\text{reach } k\}$ that all earlier draft positions $1,\dots,k{-}1$ were accepted (so $y_{1:k-1} = d_{1:k-1}$ whenever verification reaches position $k \le n$), and then conclude by induction over emitted token positions across rounds.

\paragraph{Case 1: Probabilistic sampling ($T{>}0$).}
Fix position $k \le n$ and condition on $(\mathcal{H}_{k-1},\, \text{reach } k)$ together with the draft backbone state $(\mathcal{C}_{1:N}, \mathcal{P}_{1:N}, S_{1:N}, \ell_{1:N})$, all of which are determined before sampling $d_k$. Because $\{\text{reach } k\}$ depends only on $(y_{\le 0}, d_{1:k-1})$ and the acceptance decisions at positions $1,\dots,k{-}1$, it is conditionally independent of $d_k$ given $\mathcal{H}_{k-1}$, so the conditional distribution of $d_k$ remains $q_k(v) \coloneqq q_k(v \mid d_{k-1})$. Whether $d_{k-1} \in \mathcal{P}_k$ (CRL score $S_k(d_{k-1}, \cdot)$) or $d_{k-1} \notin \mathcal{P}_k$ (fallback score $\ell_k$), $q_k$ is a valid probability distribution on $\mathcal{V}$ with $q_k(v) > 0$ for $v \in \mathcal{C}_k$, $q_k(v) = 0$ for $v \notin \mathcal{C}_k$, and $\sum_{v \in \mathcal{C}_k} q_k(v) = 1$.

Let $\alpha_k = \sum_{u \in \mathcal{C}_k} q_k(u)\min\!\big(1, \frac{p_k(u)}{q_k(u)}\big) = \sum_{u \in \mathcal{C}_k} \min(p_k(u), q_k(u))$ be the acceptance probability at position $k$. Because $\sum_{u \in \mathcal{V}} p_k(u) = \sum_{u \in \mathcal{V}} q_k(u) = 1$ and $\min(a,b) + \max(0, a-b) = a$, the unnormalized residual mass satisfies
\begin{equation}
  \label{eq:residual_norm}
  \sum_{u \in \mathcal{V}} \max\big(0,\, p_k(u) - q_k(u)\big)
  \;=\; \sum_{u \in \mathcal{V}} \big(p_k(u) - \min(p_k(u), q_k(u))\big)
  \;=\; 1 - \alpha_k.
\end{equation}
We now evaluate $\Pr(y_k = v \mid \mathcal{H}_{k-1},\, \text{reach } k)$ for every token $v \in \mathcal{V}$:
\begin{itemize}
  \item \emph{In-pool token ($v \in \mathcal{C}_k$, $q_k(v) > 0$):} Token $v$ is emitted either by proposing and accepting $d_k = v$, or by rejecting $d_k$ (probability $1 - \alpha_k$) and resampling $v$ from the normalized residual $\tilde{p}_k(v) = \max(0, p_k(v) - q_k(v)) / (1 - \alpha_k)$:
  \begin{align*}
    \Pr(y_k = v \mid \mathcal{H}_{k-1},\, \text{reach } k)
    &= q_k(v)\min\!\Big(1, \frac{p_k(v)}{q_k(v)}\Big) + (1 - \alpha_k)\frac{\max(0,\, p_k(v) - q_k(v))}{1 - \alpha_k} \\
    &= \min\big(p_k(v), q_k(v)\big) + \max\big(0,\, p_k(v) - q_k(v)\big) = p_k(v).
  \end{align*}
  (If $\alpha_k = 1$, then $p_k \equiv q_k$ everywhere and the first term alone equals $p_k(v)$.)
  \item \emph{Out-of-pool token ($v \notin \mathcal{C}_k$, $q_k(v) = 0$):} Token $v$ is never proposed, so the acceptance term is $0$. If $p_k(v) = 0$, the residual term is also $0 = p_k(v)$. If $p_k(v) > 0$, then $1 - \alpha_k \ge \sum_{u \notin \mathcal{C}_k} p_k(u) \ge p_k(v) > 0$, and the residual assigns $\tilde{p}_k(v) = \max(0, p_k(v) - 0) / (1 - \alpha_k) = p_k(v) / (1 - \alpha_k)$. Multiplying by the rejection probability $1 - \alpha_k$ yields
  \begin{equation*}
    \Pr(y_k = v \mid \mathcal{H}_{k-1},\, \text{reach } k) = 0 + (1 - \alpha_k)\frac{p_k(v)}{1 - \alpha_k} = p_k(v).
  \end{equation*}
\end{itemize}
Thus every token $v \in \mathcal{V}$, whether inside or outside $\mathcal{C}_k$ and regardless of whether CRL or fallback is used, is emitted with exact conditional probability $p_k(v)$ whenever position $k \le n$ is reached. Upon rejection at position $k$, the round terminates after emitting $y_k$; upon acceptance of all $n$ draft tokens, the bonus token at $k = n{+}1$ is drawn directly from $p_{n+1}$. Because each round commits at least one token ($m{+}1 \ge 1$) and every newly emitted token conditioned on its full preceding committed prefix follows the exact next-token distribution of $\mathcal{M}_p$, induction over global token positions shows that iterating across rounds produces sequences with the exact same joint distribution as autoregressive decoding from $\mathcal{M}_p$.

\paragraph{Case 2: Greedy decoding ($T{=}0$).}
At $T{=}0$, $\mathcal{M}_p$ is deterministic with $p_k = \delta_{g_k}$, where $g_k = \arg\max_{v \in \mathcal{V}} p_k(v)$ (with fixed tie-breaking). By induction on $k$: if $y_{1:k-1} = g_{1:k-1}$ and verification reaches position $k \le n$, \cref{alg:dleap_verify} accepts $d_k$ if and only if $d_k = g_k$ and otherwise immediately emits $y_k = g_k$ and stops (including whenever a recall miss $g_k \notin \mathcal{C}_k$ occurs, since $d_k \in \mathcal{C}_k \implies d_k \neq g_k$). If all $n$ tokens match, \cref{alg:dleap_verify} emits $y_{n+1} = g_{n+1}$. Hence every emitted position satisfies $y_j = g_j$, matching $\mathcal{M}_p$ identically across rounds.
\end{proof}

\begin{proposition}[Automatic Prefix Validity under Concurrency-Aware Truncation]
\label{prop:prefix_valid}
For active decode requests $r \in \{1,\dots,c\}$ and draft positions $i \in \{1,\dots,N\}$, let $\hat{S}_{r, i} = \prod_{k=1}^{i} \hat{q}_{r, k}$ with $\hat{q}_{r, k} \in [0, 1]$. For any global budget $B \in [0, cN]$ (breaking ties by ascending request index $r$ and then ascending position index $i$), the subset of positions selected for request $r$ among the global top-$B$ scores is always a valid contiguous prefix $\{1, \dots, n_r\}$ ($0 \le n_r \le N$).
\end{proposition}
\begin{proof}
Since $\hat{q}_{r, k} \in [0, 1]$, we have $\hat{S}_{r, i} = \hat{S}_{r, i-1} \cdot \hat{q}_{r, i} \le \hat{S}_{r, i-1}$ for all $i \ge 2$. Under tie-breaking by ascending position within each request, position $i{-}1$ strictly precedes position $i$ in the global descending order. Hence $(r, i) \in \mathrm{Top\text{-}}B \implies (r, i{-}1) \in \mathrm{Top\text{-}}B$, establishing prefix contiguity by induction on $i$.
\end{proof}

\begin{proposition}[Exactness under Prior-Step Budget $\mathrm{Top\text{-}}B^*$ Truncation]
\label{prop:lossless_trunc}
In \cref{alg:dleap_draft,alg:dleap_verify}, let the global budget $B^* \in [0, cN]$ be determined from prior-step survival scores via \cref{eq:global_top_b}, and let each request's verified prefix length $n_r \in [0, N]$ be obtained by admitting the global $\mathrm{Top\text{-}}B^*$ positions of the current step's survival curves $\hat{S}_{r,i} = \prod_{j=1}^i \hat{q}_{r,j}$ under the strict total order
\begin{equation*}
  (r', i') \succ (r, k) \;\iff\; \big(\hat{S}_{r',i'} > \hat{S}_{r,k}\big) \;\lor\; \big(\hat{S}_{r',i'} = \hat{S}_{r,k} \land r' < r\big) \;\lor\; \big(\hat{S}_{r',i'} = \hat{S}_{r,k} \land r' = r \land i' < k\big).
\end{equation*}
Then the emitted token sequence for every request $r \in \{1,\dots,c\}$ has the exact same joint distribution as autoregressive decoding from $\mathcal{M}_p$ at both $T{=}0$ and $T{>}0$.
\end{proposition}
\begin{proof}
At $T{=}0$, \cref{thm:dleap_lossless} (Case~2) holds for any $n_r \in [0, N]$, since every accepted or corrected token equals the exact greedy target token $g_{r,k}$.

At $T{>}0$, fix a request $r$ and position $k \in \{1,\dots,N\}$ within a round, and let $y_{r',\le 0}$ denote each request $r'$'s committed prefix ending at anchor $y_{r',0}$. Let $\mathcal{G}_{r,k-1} = \sigma\big(\mathcal{H}_{\mathrm{prev}},\, \mathcal{F}_{r,k-1},\, \{(y_{r',\le 0}, d_{r',1:N})\}_{r' \neq r}\big)$ denote the $\sigma$-algebra generated by prior-step history $\mathcal{H}_{\mathrm{prev}}$ (which determines $B^*$), request $r$'s prefix history $\mathcal{F}_{r,k-1} = \sigma(y_{r,\le 0},\, d_{r,1:k-1})$, and the committed prefixes and independently sampled drafts of all other requests $r' \neq r$. By definition of global $\mathrm{Top\text{-}}B^*$ admission under $\succ$, position $(r, k)$ is verified ($k \le n_r$) if and only if
\begin{equation*}
  M(r, k) \;\coloneqq\; \big|\big\{(r', i') : (r', i') \succ (r, k)\big\}\big| \;<\; B^*.
\end{equation*}
Partitioning the count $M(r, k)$ across request and position indices yields three disjoint contributions:
\begin{enumerate}
  \item \emph{Same request, earlier positions ($r' = r,\, i' < k$):} Since $\hat{q}_{r,j} \in [0,1]$, monotonicity gives $\hat{S}_{r,i'} \ge \hat{S}_{r,k}$; combined with $i' < k$, every such position satisfies $(r, i') \succ (r, k)$, contributing exactly $k{-}1$.
  \item \emph{Same request, later positions ($r' = r,\, i' > k$):} Monotonicity gives $\hat{S}_{r,i'} \le \hat{S}_{r,k}$; combined with $i' > k$, no downstream position can precede $(r, k)$ even when tied, contributing $0$.
  \item \emph{Other requests ($r' \neq r$):} Whether $(r', i') \succ (r, k)$ depends only on $\hat{S}_{r',i'}$ (determined by $(y_{r',\le 0}, d_{r',1:N})$) and $\hat{S}_{r,k}$.
\end{enumerate}
In \cref{alg:dleap_draft}, whether $d_{r,j-1} \in \mathcal{P}_{r,j}$ (CRL score $S_{r,j}(d_{r,j-1}, \cdot)$ and $\delta_{r,j}(d_{r,j-1})$) or $d_{r,j-1} \notin \mathcal{P}_{r,j}$ (fallback logits $\ell_{r,j}$ and $\delta_{r,j}{=}0$), $\hat{q}_{r,j}$ depends solely on $(y_{r,\le 0}, d_{r,j-1})$ and never inspects $d_{r,j}$, so $\hat{S}_{r,k} = \prod_{j=1}^k \hat{q}_{r,j}$ is $\mathcal{F}_{r,k-1}$-measurable. Consequently, both $M(r, k)$ and $B^*$ are $\mathcal{G}_{r,k-1}$-measurable, so the admission event $\{k \le n_r\} = \{M(r, k) < B^*\}$ belongs to $\mathcal{G}_{r,k-1}$ and is conditionally independent of $d_{r,k} \sim q_{r,k}(\cdot \mid d_{r,k-1})$ given $\mathcal{G}_{r,k-1}$. Conditioning on $\{k \le n_r\}$ therefore leaves the conditional proposal distribution of $d_{r,k}$ unchanged as $q_{r,k}(\cdot \mid d_{r,k-1})$, so \cref{thm:dleap_lossless} (Case~1) yields $\Pr(y_{r,k} = v \mid \mathcal{G}_{r,k-1},\, \text{reach } k,\, k \le n_r) = p_{r,k}(v)$ at every verified position $k \le n_r$, while at $k = n_r{+}1$ the bonus token is drawn directly from $p_{r,n_r+1}$. Finally, although the committed step length $m_r{+}1$ varies across rounds with batch load, every emitted token of request $r$ conditioned on its previously committed prefix follows the exact next-token distribution of $\mathcal{M}_p$, so induction over request $r$'s emitted token positions preserves its exact marginal sequence distribution.
\end{proof}

\section{Additional Ablations and Diagnostics}
\label{app:ablations}

\subsection{Sensitivity to Predecessor Count $K_a$}
\label{sec:ka_sensitivity}

Because CRL is trained conditioned exclusively on the ground-truth predecessor $y_{k-1}$ (\cref{sec:ral}), the predecessor fan-out $K_a$ is a purely inference-time knob requiring zero retraining: any predecessor ranked beyond top-$K_a$ simply falls back to the unrefined backbone logits $\ell_k$. \cref{tab:ka_sweep} sweeps $K_a \in \{4, 8, 12, 16\}$ on the same Qwen3-8B Block~8 checkpoint across the full GSM8K benchmark ($1{,}319$ requests, $c{=}1$, single H200, same pod per temperature).

\begin{table}[h]
  \centering
  \caption{Inference-time sensitivity to predecessor count $K_a$ on Qwen3-8B (Block~8, $N{=}7$, full GSM8K, $c{=}1$, zero retraining). Throughput deltas are measured on the same H200 pod per temperature relative to the default $K_a{=}4$.}
  \label{tab:ka_sweep}
  \vskip 0.06in
  \setlength{\tabcolsep}{6.0pt}
    \begin{tabular}{@{}cccccc@{}}
      \toprule
      & & \multicolumn{2}{c}{$T = 0$} & \multicolumn{2}{c}{$T = 1$} \\
      \cmidrule(lr){3-4}\cmidrule(lr){5-6}
      $K_a$ & $Q_{\mathrm{tot}}$ & $\tau$ & tok/s ($\Delta$) & $\tau$ & tok/s ($\Delta$) \\
      \midrule
      \textbf{4 (def.)} & 25 & 6.593 & 911.2 (0.0\%) & 6.321 & 874.1 (0.0\%) \\
      8  & 49 & 6.607 & 912.0 ($+$0.1\%) & 6.370 & 879.0 ($+$0.6\%) \\
      12 & 73 & \textbf{6.610} & \textbf{912.9} ($+$0.2\%) & 6.374 & \textbf{883.7} ($+$1.1\%) \\
      16 & 97 & 6.595 & 907.0 ($-$0.5\%) & \textbf{6.379} & 878.0 ($+$0.4\%) \\
      \bottomrule
    \end{tabular}
\end{table}

Two findings stand out. First, CRL is remarkably insensitive to $K_a$: quadrupling the refinement batch from $25$ to $97$ queries varies end-to-end throughput by at most $\pm 1.1\%$. At $T{=}0$, greedy trajectories already stay inside the top-$4$ predecessors almost everywhere, leaving $\tau$ flat ($6.593$--$6.610$) and acceptance at deep positions virtually unchanged (position~7: $0.662 \to 0.666$). Second, at $T{=}1$, stochastic sampling occasionally draws predecessors ranked $5$--$8$, so raising $K_a$ from $4$ to $8$ lifts survival at deeper positions (positions~5--7: $0.700 / 0.648 / 0.598 \to 0.711 / 0.660 / 0.612$), after which acceptance saturates ($K_a{=}16$: $0.712 / 0.663 / 0.615$) and the larger query batch slightly reduces throughput ($883.7 \to 878.0$~tok/s). Adopting $K_a{=}4$ as default captures nearly all achievable gain while keeping per-request query overhead minimal at high concurrency.

\subsection{Backbone Agnosticism: 2-Tap Convolution Ablation}
\label{app:conv_ablation}

To isolate the contribution of CRL from the 2-tap dynamic depthwise convolutions adopted from DFlash~2, \cref{tab:conv_ablation} compares drafters trained with and without 2-tap convolutions on the same 5-layer backbone (Qwen3-8B, Block~16, $N{=}15$, 2 epochs on around 800K prompts sampled from Nemotron Post-Training Dataset V2~\cite{misc'25:NemotronPostTrainingV2} with responses regenerated by Qwen3-8B under standard CE$+$TV backbone loss without Role-Aligned Loss; evaluated on NVIDIA H200 in vLLM at $c{=}1, T{=}0$ across 128 prompts per benchmark, paired with standalone draft CUDA-Graph forward latency on the same GPU).

\begin{table}[h]
  \centering
  \caption{Controlled 2-tap local convolution ablation on Qwen3-8B (Block~16, $N{=}15$, $c{=}1$, $T{=}0$, 128 prompts per benchmark, H200; DLeap rows trained without Role-Aligned Loss to isolate architectural effects). DFlash~2 includes both its 2-tap local convolution and bilinear path selector; Draft latency reports standalone CUDA-Graph forward time on the same GPU at $c{=}1$.}
  \label{tab:conv_ablation}
  \vskip 0.06in
  \small
  \setlength{\tabcolsep}{6.0pt}
    \begin{tabular}{@{}lcccccc@{}}
      \toprule
      Method & 2-Tap Conv & GSM8K & LCB & MT-Bench & Avg.\ $\tau$ / Spd. & Draft (ms) \\
      \midrule
      DFlash               & No  & 5.09 & 4.80 & 3.21 & 4.37 / 3.44\sx & 1.07 \\
      DFlash 2             & Yes & 5.56 & 5.12 & 3.28 & 4.65 / 3.50\sx & 1.24 \\
      DLeap (w/o conv)     & No  & 6.03 & 5.47 & 3.56 & 5.02 / 3.77\sx & 1.33 \\
      \textbf{DLeap (w/ conv)} & Yes & \textbf{6.39} & \textbf{5.66} & \textbf{3.71} & \textbf{5.25} / \textbf{3.80\sx} & 1.45 \\
      \bottomrule
    \end{tabular}
\end{table}

Two conclusions follow directly. First, DLeap's advantage does not rely on 2-tap convolutions: attaching CRL to a plain DFlash backbone without convolutions lifts mean accepted length $\tau$ by $+14.9\%$ ($4.37 \to 5.02$) and end-to-end speedup by $+9.6\%$ ($3.44\sx \to 3.77\sx$), already outperforming DFlash~2 with convolutions by $+8.0\%$ in $\tau$ ($5.02$ vs.\ $4.65$) and $+7.7\%$ in speedup ($3.77\sx$ vs.\ $3.50\sx$). Second, adding 2-tap convolutions to DLeap provides an orthogonal $+4.6\%$ gain in $\tau$ ($5.02 \to 5.25$, concentrated at mid-to-late block positions) at $+117\,\mu\mathrm{s}$ per draft forward ($1.33 \to 1.45$~ms), yielding a slight net speedup improvement ($3.77\sx \to 3.80\sx$) while keeping the backbone architecture matched to DFlash~2 in our main benchmarks.

\subsection{Auxiliary Confidence Heads vs.\ Native Probabilities}
\label{sec:head_vs_self}

We provide full per-benchmark diagnostics supporting the dynamic verification ablation in \cref{tab:null_ablation}. On a frozen Qwen3-8B DLeap Block~16 drafter ($N{=}15, K_a{=}4$), \cref{tab:dleap_4signals_detail} compares four acceptance signals across GSM8K, LiveCodeBench, and MT-Bench over $128$ prompts per benchmark at $T{=}0$, spanning $4{,}490$, $4{,}735$, and $13{,}125$ verification rounds. To hold the backbone and CRL weights strictly fixed across all signals in \cref{tab:null_ablation,tab:dleap_4signals_detail}, both the Confidence Head and Null Candidate probes are fitted on this frozen checkpoint using the identical $4{,}111$-parameter linear readout over the detached CRL state $x_k(y_{k-1})$ and the same $916{,}169$ valid prefix positions from $1{,}495$ conversations built from Open-PerfectBlend~\cite{misc'24:OpenPerfectBlend} prompts with responses regenerated by Qwen3-8B; matching the probe architecture and parameter budget strictly isolates the effect of supervising binary token acceptance $\mathbb{I}[d_k = g_k]$ directly versus recall misses $\mathbb{I}[g_k \notin \mathcal{C}_k]$. Temperature Scaling scales CRL logits by a scalar temperature fitted on $512$ held-out regenerated Open-PerfectBlend prompts, yielding $1.03$ for the offline $T{=}0$ expected length objective and $1.09 / 1.28$ for $T{=}0 / T{=}1$ at $c{=}96$ serving. Although direct acceptance supervision pulls Confidence Head's average length bias near zero, discarding CRL's conditional distribution over $\mathcal{C}_k$ reduces per-position AUROC by $0.079$--$0.097$ and lowers round-level accepted-length $R^2$ by $0.112$--$0.122$ across all three domains relative to Null Candidate. Combining CRL's top conditional probability with Null Candidate retains high per-position discrimination while substantially reducing cross-domain overestimation and achieving the highest round-level $R^2$ on LiveCodeBench and MT-Bench. At $T{>}0$, DLeap reuses the same $\hat{q}_k$ from \cref{eq:calibrated_prob} as an $\mathcal{F}_{r,k-1}$-measurable proxy for the unknown target acceptance probability $\sum_{b \in \mathcal{C}_k}\min(p_k(b), q_k(b))$, preserving lossless truncation (\cref{prop:lossless_trunc}) and achieving the highest $T{=}1$ serving throughput in \cref{tab:null_ablation} without retuning for each temperature.

\begin{table}[!ht]
  \centering
  \caption{Per-benchmark offline comparison of dynamic verification signals on frozen Qwen3-8B DLeap Block~16 ($N{=}15, K_a{=}4, T{=}0$; 128 prompts per benchmark with $2{,}000\times$ sequence-paired bootstrap 95\% CIs). Per-round $R^2$ and signed length bias ($\mathbb{E}[\hat{\tau}_{\mathrm{draft}}]/\mathbb{E}[\tau_{\mathrm{draft}}] - 1$) compare predicted accepted draft tokens $\hat{\tau}_{\mathrm{draft}} = \sum_{i=1}^{N} \prod_{k=1}^{i} \hat{q}_k$ against true accepted draft tokens $\tau_{\mathrm{draft}} = \tau - 1$.}
  \label{tab:dleap_4signals_detail}
  \vskip 0.06in
  \small
  \setlength{\tabcolsep}{4.5pt}
    \begin{tabular}{@{}llccc@{}}
      \toprule
      Benchmark & Verification Signal & Per-Position AUROC $\uparrow$ & Per-Round $R^2$ $\uparrow$ & Signed Length Bias \\
      \midrule
      \multirow{4}{*}{GSM8K}
        & Confidence Head                             & 0.842 {\scriptsize [0.836, 0.849]} & 0.493 {\scriptsize [0.465, 0.518]} & +0.027 {\scriptsize [+0.013, +0.042]} \\
        & CRL Prob.\ ($\max \tilde{q}_k$)             & \textbf{0.937} {\scriptsize [0.932, 0.941]} & 0.604 {\scriptsize [0.581, 0.626]} & +0.045 {\scriptsize [+0.032, +0.057]} \\
        & CRL Prob.\ + Temp.\ Scaling                 & \textbf{0.937} {\scriptsize [0.932, 0.941]} & \textbf{0.607} {\scriptsize [0.584, 0.628]} & +0.032 {\scriptsize [+0.019, +0.044]} \\
        & \textbf{CRL Prob.\ + Null Candidate (Ours)} & 0.935 {\scriptsize [0.930, 0.939]} & 0.605 {\scriptsize [0.582, 0.627]} & \textbf{+0.002} {\scriptsize [$-$0.010, +0.014]} \\
      \midrule
      \multirow{4}{*}{LiveCodeBench}
        & Confidence Head                             & 0.802 {\scriptsize [0.793, 0.811]} & 0.481 {\scriptsize [0.443, 0.515]} & \textbf{+0.050} {\scriptsize [+0.013, +0.093]} \\
        & CRL Prob.\ ($\max \tilde{q}_k$)             & \textbf{0.906} {\scriptsize [0.899, 0.913]} & 0.564 {\scriptsize [0.532, 0.594]} & +0.194 {\scriptsize [+0.171, +0.219]} \\
        & CRL Prob.\ + Temp.\ Scaling                 & \textbf{0.906} {\scriptsize [0.899, 0.913]} & 0.576 {\scriptsize [0.545, 0.604]} & +0.175 {\scriptsize [+0.151, +0.200]} \\
        & \textbf{CRL Prob.\ + Null Candidate (Ours)} & 0.899 {\scriptsize [0.892, 0.906]} & \textbf{0.603} {\scriptsize [0.576, 0.628]} & +0.097 {\scriptsize [+0.073, +0.124]} \\
      \midrule
      \multirow{4}{*}{MT-Bench}
        & Confidence Head                             & 0.824 {\scriptsize [0.813, 0.835]} & 0.520 {\scriptsize [0.478, 0.560]} & \textbf{+0.008} {\scriptsize [$-$0.020, +0.037]} \\
        & CRL Prob.\ ($\max \tilde{q}_k$)             & \textbf{0.905} {\scriptsize [0.898, 0.912]} & 0.617 {\scriptsize [0.581, 0.650]} & +0.179 {\scriptsize [+0.152, +0.206]} \\
        & CRL Prob.\ + Temp.\ Scaling                 & \textbf{0.905} {\scriptsize [0.898, 0.912]} & 0.625 {\scriptsize [0.589, 0.657]} & +0.154 {\scriptsize [+0.128, +0.180]} \\
        & \textbf{CRL Prob.\ + Null Candidate (Ours)} & 0.903 {\scriptsize [0.895, 0.910]} & \textbf{0.639} {\scriptsize [0.607, 0.669]} & +0.024 {\scriptsize [+0.006, +0.043]} \\
      \bottomrule
    \end{tabular}
\end{table}

\cref{tab:head_vs_self} shows the same phenomenon on the official Qwen3-8B DSpark Block~7 checkpoint ($N{=}7$, $128$ prompts per benchmark), comparing its trained auxiliary confidence head against its own Markov output probabilities ($\max q$). Across all four $T \in \{0, 1\} \times \{\text{GSM8K}, \text{MT-Bench}\}$ settings, the drafter's native token probabilities achieve higher per-position discrimination AUROC ($+0.009$ to $+0.031$) than the separately trained confidence head, while also matching or exceeding per-round accepted length $R^2$ on three of the four settings.

\begin{table}[!ht]
  \centering
  \caption{Auxiliary trained confidence head vs.\ native Markov output probabilities ($\max q$) on the official Qwen3-8B DSpark checkpoint ($N{=}7$, 128 prompts per benchmark). Native probabilities achieve higher per-position AUROC across all four settings.}
  \label{tab:head_vs_self}
  \vskip 0.06in
  \small
  \setlength{\tabcolsep}{6.5pt}
    \begin{tabular}{@{}lccccc@{}}
      \toprule
      & & \multicolumn{2}{c}{Per-Position AUROC $\uparrow$} & \multicolumn{2}{c}{Per-Round $R^2$ $\uparrow$} \\
      \cmidrule(lr){3-4}\cmidrule(lr){5-6}
      Acceptance Signal & $T$ & GSM8K & MT-Bench & GSM8K & MT-Bench \\
      \midrule
      Trained confidence head & 0 & 0.901 & 0.861 & 0.361 & 0.517 \\
      Native Markov $\max q$  & 0 & \textbf{0.925} & \textbf{0.892} & \textbf{0.470} & \textbf{0.521} \\
      \addlinespace[2pt]
      Trained confidence head & 1 & 0.884 & 0.840 & 0.350 & \textbf{0.472} \\
      Native Markov $\max q$  & 1 & \textbf{0.893} & \textbf{0.854} & \textbf{0.414} & 0.422 \\
      \bottomrule
    \end{tabular}
\end{table}

\subsection{Out-of-Pool Tail Proposal at $T{>}0$}
\label{app:tail_proposal}

Because CRL restricts its conditional proposal distribution to the recalled candidate pool $\mathcal{C}_k$ (top-$16$), the per-position acceptance rate under $T{>}0$ sampling is bounded above by $p_k(\mathcal{C}_k)$. A natural question is whether allowing lossless proposals outside $\mathcal{C}_k$ improves stochastic acceptance on open-ended tasks. We tested an exact mixture proposal at inference time (zero retraining) combining CRL's in-pool re-ranking with the backbone's unrefined tail distribution $\bar{q}_{k,T} = \mathrm{softmax}(\ell_k / T)$:
\begin{equation*}
  q_k^{\mathrm{mix}}(b) = \begin{cases}
    \rho_k \cdot \mathrm{softmax}\!\big(S_k(d_{k-1}, \cdot)/T\big)[b], & b \in \mathcal{C}_k, \\
    \bar{q}_{k,T}(b), & b \notin \mathcal{C}_k,
  \end{cases}
\end{equation*}
where $\rho_k = \sum_{b \in \mathcal{C}_k} \bar{q}_{k,T}(b)$, falling back to $\ell_{k+1}$ whenever an out-of-pool token is sampled. Evaluated at $T{=}1$ across $960$ requests (GSM8K 400, MT-Bench 160, AlpacaEval 400) over two random seeds, enabling out-of-pool tail proposals \emph{reduced} mean accepted length to $\times 0.970$ and $\times 0.965$, dropping to $\times 0.96$ on AlpacaEval, while adding $\sim\!275\,\mu\mathrm{s}$ to each draft forward pass ($+19.0\%$ of standalone drafter latency, or $+2.7\%$ of full round time). Under the retrieval view, this occurs because the mass-covering forward-KL backbone assigns wider marginal mass to the tail, so $1 - \rho_k$ systematically overestimates the conditional recall miss rate; diverting probability mass away from CRL's sharp in-pool distribution toward rarely accepted tail tokens, which also lose conditional refinement at subsequent positions, lowers end-to-end accepted length. Restricting $T{>}0$ sampling to $\mathcal{C}_k$ is therefore both faster and more effective.

\subsection{Qualitative Interpretability: DSpark vs.\ DLeap}
\label{app:case_study}

\begin{figure}[!ht]
  \centering
  \includegraphics[width=\textwidth]{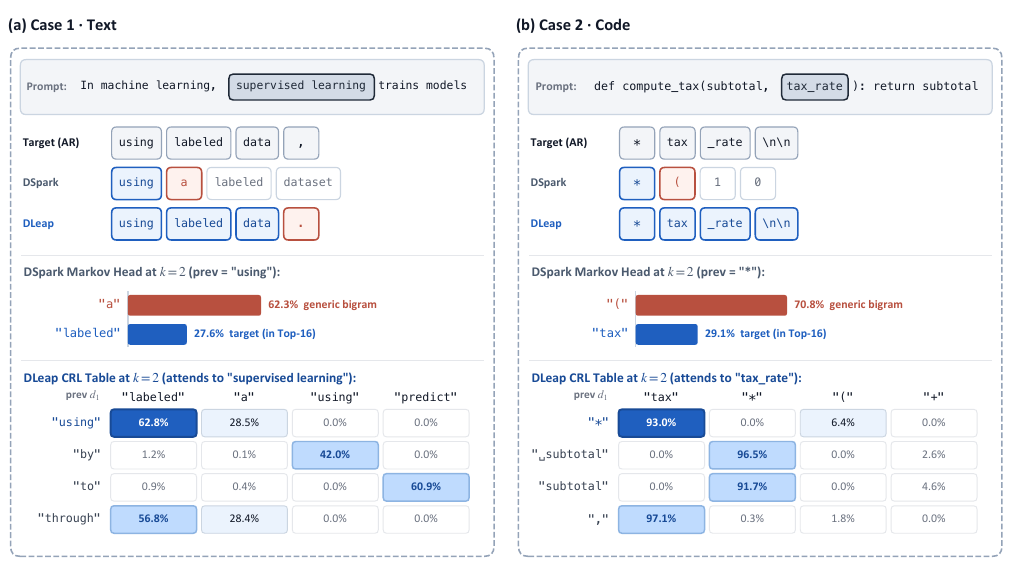}
  \caption{Qualitative comparison of Official Qwen3-8B DSpark (Block~7) and Qwen3-8B DLeap (Block~8) on two raw completion prompts ($T{=}0$, first four draft positions shown). Top: target continuation and drafted prefixes. Middle: DSpark Markov output probabilities at $k{=}2$. Bottom: DLeap CRL conditional probability tables across the top-$4$ predecessors $d_1$ at $k{=}2$. Leading BPE spaces are omitted except where distinguishing \texttt{"\textvisiblespace subtotal"} from \texttt{"subtotal"}.}
  \label{fig:app_case_study}
\end{figure}

To make CRL's mechanism concrete, \cref{fig:app_case_study} compares the official Qwen3-8B DSpark (Block~7) and our Qwen3-8B DLeap (Block~8, $N{=}7, K_a{=}4$) on two raw completion prompts (no chat template) under greedy decoding ($T{=}0$) against identical Qwen3-8B target continuations. Both drafters run one parallel backbone pass followed by sequential token selection, isolating how strong causality via CRL's context attention compares against weak causality in DSpark's Markov head.

\paragraph{Case 1 (Text): Overriding Generic Bigrams via Context Attention.}
Given \texttt{"In machine learning, supervised learning trains models"}, the target continuation begins \texttt{"using"}, \texttt{"labeled"}, \texttt{"data"}, \texttt{","}. At $k{=}2$, DSpark's own backbone already ranks \texttt{"labeled"} first ($57.3\%$) inside its top-16 candidate pool. Without context attention, however, its Markov head overrides this prediction in favor of the generic bigram \texttt{"using"}$\to$\texttt{"a"} ($62.3\%$) over \texttt{"labeled"} ($27.6\%$), truncating the draft after $1$ accepted token. DLeap's CRL instead attends to \texttt{"supervised learning"} in the cached context KV and produces distinct, semantically coherent rows across candidate predecessors: \texttt{"using"} and \texttt{"through"} both select \texttt{"labeled"} ($62.8\%$ and $56.8\%$), whereas \texttt{"by"} switches to \texttt{"using"} ($42.0\%$, as in \emph{``trains models by using''}) and \texttt{"to"} switches to \texttt{"predict"} ($60.9\%$, as in \emph{``trains models to predict''}). Walking from $d_1{=}\texttt{"using"}$ accepts all three content tokens (\texttt{"using labeled data"}, differing only on trailing punctuation \texttt{"."} vs.\ \texttt{","}).

\paragraph{Case 2 (Code): Preventing Markov Overrides and Chaining Multi-Token Identifiers.}
Given \texttt{def compute\_tax(subtotal, tax\_rate): return subtotal}, the target continuation begins \texttt{"*"}, \texttt{"tax"}, \texttt{"\_rate"}, \texttt{"\textbackslash n\textbackslash n"}. At $k{=}2$, DSpark's own backbone already places $97.9\%$ probability on \texttt{"tax"} (vs.\ $1.6\%$ on \texttt{"("}), yet its Markov head reverses this distribution into $70.8\%$ on the generic continuation \texttt{"("} versus $29.1\%$ on \texttt{"tax"}, overriding a correct backbone prediction and stopping after $1$ accepted token. In contrast, DLeap's CRL table at $k{=}2$ reflects both syntax and the local parameter \texttt{tax\_rate}: after an operator (\texttt{"*"}) or separator (\texttt{","}), CRL selects \texttt{"tax"} ($93.0\%$ and $97.1\%$); after an identifier (\texttt{"\textvisiblespace subtotal"} or \texttt{"subtotal"}), it switches to \texttt{"*"} ($96.5\%$ and $91.7\%$, assigning $0.0\%$ to \texttt{"tax"}). At $k{=}3$, CRL further resolves a backbone mistake: conditioned on $d_2{=}\texttt{"tax"}$ and \texttt{tax\_rate}, it overturns the backbone's top-1 \texttt{"tax"} ($52.1\%$) in favor of \texttt{"\_rate"} ($97.2\%$), accepting all four shown tokens.

\subsection{Sequential vs.\ Parallel Refinement with Strong Causality (\texorpdfstring{DFly2$^*$}{DFly2*})}
\label{app:dfly2_ablation}

\paragraph{Scope of Dense Backbone Adaptation.}
DFly2~\cite{arxiv'26:DFly2} targets large native sparse-attention models (DeepSeek-V4.1-Flash, GLM-5.3-Flash, and Hunyuan-4 Flash) using a 3-layer MoE drafter at short block length ($N{=}5$). Its core system mechanisms, \emph{KV sharing} and \emph{index sharing}, reuse the target's compressed KV cache and sparse indexer selections, which do not exist in dense GQA models such as Qwen3-8B. To isolate the refinement paradigm under matched dense backbone conditions (\emph{Semi-AR + Strong} vs.\ \emph{Parallel + Strong} in \cref{tab:paradigms}), we construct \textbf{DFly2$^*$}, which attaches DFly2's sequential \emph{intra-block correction} module and full-vocabulary LM head readout onto our exact 5-layer dense GQA backbone (with 2-tap dynamic convolutions) and trains it from scratch on the same regenerated Open-PerfectBlend data and schedules with $0.1\,\mathcal{L}_{\mathrm{ce}} + 0.9\,\mathcal{L}_{\mathrm{tv}}$ supervision.

\begin{table}[!ht]
  \centering
  \caption{Controlled comparison between sequential refinement with strong causality (\textbf{DFly2$^*$}, adapting DFly2's intra-block correction module to our shared 5-layer dense backbone without sparse KV or index sharing) and block-parallel drafters across all nine Qwen3-8B benchmarks on a single NVIDIA H200 GPU. Latency columns report per-stage standalone CUDA-Graph draft time at $c{=}1$ (ms/round); serving columns report 9-benchmark mean wall-clock speedup over AR / mean accepted length $\tau$ at $c{=}1$. \textbf{Bold} marks the best speedup in each block.}
  \label{tab:app_dfly2_ablation}
  \vskip 0.06in
  \small
  \renewcommand{\arraystretch}{1.14}
  \setlength{\tabcolsep}{5.8pt}
  \begin{tabular}{llcccc cc}
    \toprule
    & & \multicolumn{4}{c}{\textbf{Per-Stage Draft Latency (ms, $c{=}1$)}} & \multicolumn{2}{c}{\textbf{End-to-End Serving ($c{=}1$)}} \\
    \cmidrule(lr){3-6}\cmidrule(lr){7-8}
    \textbf{Setting} & \textbf{Method} & Backbone & LM Head & Refine & Total & Greedy ($T{=}0$) & Stochastic ($T{=}1$) \\
    \midrule
    \multirow{5}{*}{Block 8 ($N{=}7$)}
      & DFlash   & 0.75 & 0.32 & 0.00 & 1.06 & 3.69\sx\tsep 4.96 & 3.30\sx\tsep 4.31 \\
      & DSpark   & 0.74 & 0.31 & 0.28 & 1.32 & 3.88\sx\tsep 5.32 & 3.70\sx\tsep 5.03 \\
      & DFlash 2 & 0.86 & 0.35 & 0.02 & 1.24 & 3.96\sx\tsep 5.33 & 3.70\sx\tsep 4.95 \\
      & DFly2$^*$& 0.89 & 2.18 & 0.55 & 3.62 & 3.01\sx\tsep 5.58 & 2.98\sx\tsep 5.35 \\
      & \cellcolor{dleapbg}\textbf{DLeap} & \cellcolor{dleapbg}0.86 & \cellcolor{dleapbg}0.35 & \cellcolor{dleapbg}0.21 & \cellcolor{dleapbg}1.43 & \cellcolor{dleapbg}\textbf{4.12\sx}\tsep 5.55 & \cellcolor{dleapbg}\textbf{3.84\sx}\tsep 5.18 \\
    \midrule
    \multirow{5}{*}{Block 16 ($N{=}15$)}
      & DFlash   & 0.75 & 0.32 & 0.00 & 1.07 & 4.24\sx\tsep 5.45 & 3.36\sx\tsep 4.37 \\
      & DSpark   & 0.75 & 0.31 & 0.58 & 1.64 & 4.26\sx\tsep 6.17 & 3.97\sx\tsep 5.60 \\
      & DFlash 2 & 0.86 & 0.36 & 0.02 & 1.24 & 4.73\sx\tsep 6.26 & 4.16\sx\tsep 5.47 \\
      & DFly2$^*$& 0.87 & 4.65 & 1.15 & 6.66 & 2.81\sx\tsep 6.93 & 2.62\sx\tsep 6.37 \\
      & \cellcolor{dleapbg}\textbf{DLeap} & \cellcolor{dleapbg}0.86 & \cellcolor{dleapbg}0.36 & \cellcolor{dleapbg}0.23 & \cellcolor{dleapbg}1.45 & \cellcolor{dleapbg}\textbf{5.04\sx}\tsep 6.80 & \cellcolor{dleapbg}\textbf{4.47\sx}\tsep 5.99 \\
    \bottomrule
  \end{tabular}
\end{table}

\paragraph{Acceptance vs.\ Latency Across Target Scales and Block Lengths.}
\cref{tab:app_dfly2_ablation} highlights both why sequential context refinement excels in DFly2's native setting and why parallel retrieval is required to scale block length and serve compact dense targets:
\begin{itemize}
  \setlength{\itemsep}{2pt}
  \setlength{\parskip}{0pt}
  \item \textbf{Strong Causality Maximizes Acceptance.} Stepping sequentially across the block with full-vocabulary projections gives DFly2$^*$ the highest mean accepted length across all settings ($\tau{=}5.58 / 5.35$ on Block~8 and $\tau{=}6.93 / 6.37$ on Block~16 at $T{=}0 / 1$, reaching $\tau{=}10.85$ on HumanEval at Block~16, $T{=}0$). This result confirms that coupling realized predecessors with context attention continues to improve token acceptance at deep positions. By decoupling top-$K$ candidate recall from single-pass parallel CRL, DLeap retains $98.1\%$--$99.5\%$ of DFly2$^*$'s accepted length at $T{=}0$ and $94.0\%$--$96.8\%$ at $T{=}1$.
  \item \textbf{Sensitivity to Target Scale and Draft Horizon.} In DFly2's native deployment regime, namely large multi-GPU sparse models served under TP8 with short draft blocks ($N{=}5$), target verification dominates per-round latency and TP8 shards drafter weights across devices, so five sequential refinement steps add negligible relative overhead and translate high $\tau$ directly into end-to-end speedup. On a compact single-GPU dense target such as Qwen3-8B, however, target verification itself takes only a few milliseconds, making wall-clock speedup highly sensitive to $T_{\mathrm{draft}}$ in \cref{eq:tpot}. Without candidate pool pruning, executing $N$ sequential correction steps ($0.55 \to 1.15$~ms, $2.07\sx$) and $N$ full-vocabulary ($V{=}151{,}936$) LM head projections ($2.18 \to 4.65$~ms) raises DFly2$^*$'s drafting time to $3.62$~ms on Block~8 and $6.66$~ms on Block~16 ($4.6\sx$ slower than DLeap). Consequently, on Qwen3-8B its speedup at $c{=}1$ declines from 3.01\sx/2.98\sx{} on Block~8 to 2.81\sx/2.62\sx{} on Block~16; under fixed-length Block~16 high-concurrency serving, it likewise trails DLeap at both $c{=}32$ (1.64\sx/1.48\sx{} vs.\ 2.00\sx/1.82\sx{}) and $c{=}96$ (1.14\sx/1.07\sx{} vs.\ 1.27\sx/1.18\sx{}). Parallelizing refinement with strong causality over recalled top-$K$ pools keeps DLeap's drafting latency flat at $1.43 \to 1.45$~ms, delivering 1.29\sx--1.37\sx{} higher speedup on Block~8 and 1.71\sx--1.79\sx{} higher speedup on Block~16.
\end{itemize}

\section{Full High-Concurrency Per-Benchmark Results}
\label{app:high_c}

\cref{tab:app_high_c_full} reports the full per-benchmark high-concurrency results across all nine Qwen3-8B datasets summarized in \cref{tab:high_c_8b}.

\begin{table}[!ht]
  \centering
  \caption{Full per-benchmark high-concurrency wall-clock speedup ($\times$ over AR) on Qwen3-8B (Block 16, NVIDIA H200). $^\dagger$Denotes dynamic verification; \emph{$\tau$/ver.}\ reports mean accepted length and average verified drafts per round. \textbf{Bold} marks the best speedup in each block.}
  \label{tab:app_high_c_full}
  \vskip 0.06in
  \renewcommand{\arraystretch}{1.13}
    \resizebox{\textwidth}{!}{%
      \setlength{\tabcolsep}{4.2pt}
      \begin{tabular}{l ccc ccc ccc @{\hspace{9pt}}cc}
        \toprule
        & \multicolumn{3}{c}{\textbf{Math}} & \multicolumn{3}{c}{\textbf{Code}} & \multicolumn{3}{c}{\textbf{Chat}} & \multicolumn{2}{c}{\textbf{Overall}} \\
        \cmidrule(lr){2-4}\cmidrule(lr){5-7}\cmidrule(lr){8-10}\cmidrule(l{9pt}){11-12}
        \textbf{Method} & GSM8K & MATH & AIME25 & HumEval & MBPP & LCB & MT-Bench & Alpaca & Arena-Hard & \textbf{Avg.} & $\tau$\tsep ver. \\
        \midrule
        \rowcolor{subhdrbg}
        \multicolumn{12}{l}{\textit{Medium Concurrency ($c{=}32$), Greedy ($T{=}0$)}} \\
        DFlash                   & 2.23\sx & 2.20\sx & 1.66\sx & 2.47\sx & 1.73\sx & 1.56\sx & 1.36\sx & 1.02\sx & 1.21\sx & 1.72\sx & 5.44\tsep 15.0 \\
        DSpark                   & 2.45\sx & 2.44\sx & 1.84\sx & 2.57\sx & 1.87\sx & 1.67\sx & 1.43\sx & 1.07\sx & 1.29\sx & 1.85\sx & 6.16\tsep 15.0 \\
        DFlash 2                 & 2.48\sx & 2.51\sx & 1.89\sx & 2.66\sx & 1.93\sx & 1.68\sx & 1.47\sx & 1.12\sx & 1.33\sx & 1.90\sx & 6.25\tsep 15.0 \\
        DLeap                    & 2.58\sx & 2.60\sx & 1.99\sx & 2.84\sx & 2.05\sx & 1.77\sx & 1.55\sx & 1.17\sx & 1.41\sx & 2.00\sx & 6.79\tsep 15.0 \\
        \addlinespace[1.5pt]
        \arrayrulecolor{black!20}\hline\arrayrulecolor{black}
        \addlinespace[1.5pt]
        DSpark$^\dagger$         & 2.82\sx & 2.96\sx & \textbf{2.27\sx} & 2.77\sx & 2.30\sx & \textbf{1.94\sx} & 1.72\sx & 1.60\sx & 1.82\sx & 2.24\sx & 5.88\tsep 8.06 \\
        \rowcolor{dleapbg}
        \textbf{DLeap$^\dagger$} & \textbf{2.93\sx} & \textbf{3.08\sx} & 2.25\sx & \textbf{2.99\sx} & \textbf{2.37\sx} & 1.92\sx & \textbf{1.90\sx} & \textbf{1.68\sx} & \textbf{1.94\sx} & \textbf{2.34\sx} & 6.56\tsep 8.74 \\
        \midrule
        \rowcolor{subhdrbg}
        \multicolumn{12}{l}{\textit{Medium Concurrency ($c{=}32$), Stochastic ($T{=}1$)}} \\
        DFlash                   & 1.75\sx & 1.66\sx & 1.23\sx & 2.43\sx & 1.42\sx & 1.36\sx & 1.13\sx & 0.85\sx & 0.97\sx & 1.42\sx & 4.37\tsep 15.0 \\
        DSpark                   & 2.20\sx & 2.10\sx & 1.48\sx & 2.52\sx & 1.73\sx & 1.55\sx & 1.31\sx & 0.99\sx & 1.15\sx & 1.67\sx & 5.59\tsep 15.0 \\
        DFlash 2                 & 2.22\sx & 2.13\sx & 1.50\sx & 2.93\sx & 1.71\sx & 1.51\sx & 1.31\sx & 1.02\sx & 1.14\sx & 1.72\sx & 5.47\tsep 15.0 \\
        DLeap                    & 2.33\sx & 2.23\sx & 1.63\sx & \textbf{3.11\sx} & 1.82\sx & 1.61\sx & 1.38\sx & 1.04\sx & 1.21\sx & 1.82\sx & 6.07\tsep 15.0 \\
        \addlinespace[1.5pt]
        \arrayrulecolor{black!20}\hline\arrayrulecolor{black}
        \addlinespace[1.5pt]
        DSpark$^\dagger$         & 2.53\sx & 2.67\sx & 1.77\sx & 2.20\sx & 2.20\sx & \textbf{1.75\sx} & \textbf{1.75\sx} & 1.50\sx & 1.68\sx & 2.01\sx & 5.37\tsep 7.81 \\
        \rowcolor{dleapbg}
        \textbf{DLeap$^\dagger$} & \textbf{2.70\sx} & \textbf{2.75\sx} & \textbf{1.93\sx} & 2.90\sx & \textbf{2.29\sx} & \textbf{1.75\sx} & \textbf{1.75\sx} & \textbf{1.57\sx} & \textbf{1.77\sx} & \textbf{2.16\sx} & 5.89\tsep 8.25 \\
        \midrule
        \rowcolor{subhdrbg}
        \multicolumn{12}{l}{\textit{High Concurrency ($c{=}96$), Greedy ($T{=}0$)}} \\
        DFlash                   & 1.04\sx & 1.13\sx & 1.67\sx & 1.45\sx & 0.96\sx & 1.14\sx & 0.96\sx & 0.50\sx & 0.61\sx & 1.05\sx & 5.43\tsep 15.0 \\
        DSpark                   & 1.16\sx & 1.26\sx & 1.85\sx & 1.84\sx & 1.06\sx & 1.21\sx & 1.03\sx & 0.52\sx & 0.66\sx & 1.18\sx & 6.15\tsep 15.0 \\
        DFlash 2                 & 1.20\sx & 1.30\sx & 1.87\sx & 1.90\sx & 1.12\sx & 1.22\sx & 1.09\sx & 0.56\sx & 0.69\sx & 1.22\sx & 6.24\tsep 15.0 \\
        DLeap                    & 1.25\sx & 1.36\sx & 2.02\sx & 1.99\sx & 1.16\sx & 1.25\sx & 1.11\sx & 0.58\sx & 0.72\sx & 1.27\sx & 6.80\tsep 15.0 \\
        \addlinespace[1.5pt]
        \arrayrulecolor{black!20}\hline\arrayrulecolor{black}
        \addlinespace[1.5pt]
        DSpark$^\dagger$         & 1.41\sx & 1.58\sx & 2.09\sx & 2.02\sx & 1.46\sx & 1.42\sx & 1.32\sx & 0.97\sx & 1.14\sx & 1.49\sx & 5.77\tsep 7.46 \\
        \rowcolor{dleapbg}
        \textbf{DLeap$^\dagger$} & \textbf{1.45\sx} & \textbf{1.65\sx} & \textbf{2.18\sx} & \textbf{2.13\sx} & \textbf{1.48\sx} & \textbf{1.47\sx} & \textbf{1.41\sx} & \textbf{1.01\sx} & \textbf{1.16\sx} & \textbf{1.55\sx} & 6.50\tsep 8.17 \\
        \midrule
        \rowcolor{subhdrbg}
        \multicolumn{12}{l}{\textit{High Concurrency ($c{=}96$), Stochastic ($T{=}1$)}} \\
        DFlash                   & 0.82\sx & 0.86\sx & 1.23\sx & 1.77\sx & 0.80\sx & 0.92\sx & 0.79\sx & 0.41\sx & 0.49\sx & 0.90\sx & 4.37\tsep 15.0 \\
        DSpark                   & 1.05\sx & 1.10\sx & 1.49\sx & 1.86\sx & 0.98\sx & 1.08\sx & 0.93\sx & 0.49\sx & 0.59\sx & 1.06\sx & 5.59\tsep 15.0 \\
        DFlash 2                 & 1.08\sx & 1.13\sx & 1.56\sx & 2.14\sx & 1.00\sx & 1.12\sx & 0.96\sx & 0.50\sx & 0.60\sx & 1.12\sx & 5.49\tsep 15.0 \\
        DLeap                    & 1.14\sx & 1.18\sx & 1.63\sx & 2.31\sx & 1.07\sx & 1.16\sx & 1.01\sx & 0.52\sx & 0.63\sx & 1.18\sx & 6.04\tsep 15.0 \\
        \addlinespace[1.5pt]
        \arrayrulecolor{black!20}\hline\arrayrulecolor{black}
        \addlinespace[1.5pt]
        DSpark$^\dagger$         & 1.32\sx & 1.44\sx & 1.79\sx & 2.21\sx & 1.36\sx & 1.32\sx & 1.21\sx & 0.91\sx & 1.04\sx & 1.40\sx & 5.28\tsep 7.21 \\
        \rowcolor{dleapbg}
        \textbf{DLeap$^\dagger$} & \textbf{1.35\sx} & \textbf{1.48\sx} & \textbf{1.86\sx} & \textbf{2.53\sx} & \textbf{1.39\sx} & \textbf{1.35\sx} & \textbf{1.28\sx} & \textbf{0.94\sx} & \textbf{1.07\sx} & \textbf{1.47\sx} & 5.80\tsep 7.61 \\
        \bottomrule
      \end{tabular}%
    }
\end{table}

\section{Implementation Details}
\label{app:additional}

\paragraph{Datasets and Evaluation Protocol.}
On \emph{Qwen3-8B} (36 layers, dense GQA), we evaluate across all 4,378 requests spanning nine benchmarks with thinking disabled and \texttt{max\_new\_tokens=1024}: Math (GSM8K: 1,319; MATH-500: 500; AIME25: 30), Code (HumanEval: 164; MBPP: 500; LiveCodeBench: 400), and Chat (MT-Bench: 160; AlpacaEval: 805; Arena-Hard: 500). Reported averages are the unweighted arithmetic mean across the nine benchmarks. On \emph{Qwen3.8-27B} (evaluated with the official FP8 target weights), we evaluate on five benchmarks spanning all three domains (GSM8K, MATH-500, HumanEval, MBPP, MT-Bench) under the official \texttt{xhigh} thinking recipe (\texttt{temperature=1.0}, \texttt{top\_p=0.95}, \texttt{top\_k=20}, \texttt{reasoning\_effort="xhigh"}, \texttt{max\_new\_tokens=4096}, \texttt{max\_model\_len=16384}), comparing against Qwen3.8-27B's built-in seven-token MTP, the community DSpark drafter~\cite{misc'26:Qwen38-27B-DSpark} (\url{https://huggingface.co/RadixArk/Qwen3.8-27B-DSpark}, matching DFlash~2's reported comparison), and the official DFlash~2 drafter~\cite{misc'26:Qwen38-27B-DFlash2} (\url{https://huggingface.co/incoai/Qwen3.8-27B-DFlash2})\ifdefined\ispreprint; our Qwen3.8-27B DLeap weights are released at \url{https://huggingface.co/lamda-effml/Qwen3.8-27B-DLeap}\fi. For the long-context reasoning and static coding-agent suite (\cref{tab:long_ctx_27b}), we evaluate Qwen3.8-27B at $c{=}1$ with \texttt{max\_model\_len=40960} across four 30-prompt benchmarks: AIME25 (full 30), HMMT25 (full 30 from MathArena Feb~2025), LiveCodeBench (30 hard problems), all with \texttt{max\_new\_tokens=32768}, and SWE-Bench (30 static prompts from \texttt{SWE-bench\_Lite\_oracle}, \texttt{max\_new\_tokens=8192}), reporting unified end-to-end speedup over AR. On \emph{Step-3.7-Flash} ($N{=}5$), we evaluate on a single 8$\times$H200 node (TP8$\times$DP1, EP8) in vLLM with unified Full CUDA Graph capture (\texttt{max\_cudagraph\_capture\_size=2048}), \texttt{max\_model\_len=32768}, and maximum concurrency $c{=}64$ under both $T{=}0$ and $T{=}1.0$ ($\text{top\_p}{=}0.95$) across seven benchmarks (GSM8K, HumanEval, MBPP, and MT-Bench at 4K max output tokens; MATH-500 at 8K; AIME25 and LiveCodeBench at 16K). Across all benchmarks, \emph{speedup} is measured as wall-clock output tokens per second divided by standard autoregressive (AR) decoding under the same hardware and serving configuration, and \emph{mean accepted length} ($\tau$) counts committed output tokens per speculative round (including the bonus token). At $T{=}1$, all methods use lossless probabilistic speculative sampling with both draft and target temperatures set to $T{=}1.0$.

\begin{table}[!ht]
  \centering
  \caption{Target model and DLeap drafter architecture specifications across evaluated targets. Trainable parameter counts exclude the frozen shared target token embeddings $E$ and LM head $W_{\mathrm{out}}$.}
  \label{tab:arch_specs}
  \vskip 0.06in
  \resizebox{\textwidth}{!}{%
      \setlength{\tabcolsep}{6.0pt}
      \begin{tabular}{@{}lccc@{}}
        \toprule
        \textbf{Specification} & \textbf{Qwen3-8B (B8 / B16)} & \textbf{Qwen3.8-27B (B8)} & \textbf{Step-3.7-Flash ($\boldsymbol{N{=}5}$)} \\
        \midrule
        \multicolumn{4}{@{}l}{\emph{Target Model}} \\
        Layers \& attention type & 36L dense GQA (32Q / 8KV) & 64L hybrid (48 GDN + 16 Full Attn) & 45L MoE (3:1 SWA + Full Attn, 288E+1S) \\
        Hidden size $D$ / Vocab size $V$ & $4{,}096$ / $151{,}936$ & $5{,}120$ / $248{,}320$ & $4{,}096$ / $128{,}896$ \\
        Serving weight precision & BF16 & FP8 & FP8 (TP8, 8$\times$H200) \\
        \midrule
        \multicolumn{4}{@{}l}{\emph{Parallel Recall Backbone (5 Decoder Layers)}} \\
        Block size & B8 ($N{=}7$) \& B16 ($N{=}15$) & B8 ($N{=}7$) & Shift-1 ($N{=}5$) \\
        Layers $L$ / hidden size $D$ & $5$ / $4{,}096$ & $5$ / $5{,}120$ & $5$ / $4{,}096$ \\
        GQA heads ($H_q$ / $H_{kv}$) & $32$ Q / $8$ KV & $32$ Q / $8$ KV & $96$ Q / $8$ KV \\
        Head dim $d_h$ ($Q$ / $KV$ width) & $128$ ($4{,}096$ / $1{,}024$) & $128$ ($4{,}096$ / $1{,}024$) & $128$ ($12{,}288$ / $1{,}024$) \\
        Q/K norm \& attn gate & Per-head Q/K RMSNorm, no gate & Per-head Q/K RMSNorm, no gate & Zero-centered RMSNorm, per-head gate \\
        FFN (SwiGLU intermediate) & $12{,}288$ & $17{,}408$ & $16{,}384$ (clamped at $7.0$) \\
        RMSNorm $\epsilon$ & $10^{-6}$ (standard) & $10^{-6}$ (standard; target zero-centered) & $10^{-5}$ (zero-centered) \\
        RoPE $\theta$ \& rotary dim & $10^{6}$ (full $128$) & $10^{7}$ (full $128$) & $5 \times 10^{6}$ (full $128$) \\
        Context KV (0-indexed taps) & Full self-KV (1, 9, 17, 25, 33) & SWA-2048 self-KV (5, 19, 33, 47, 61) & SWA-2048 self-KV (4, 16, 24, 32, 40) \\
        Context fusion module & $\mathrm{Linear}(5D{\to}D) + \mathrm{RMSNorm}$ (83.9M) & $\mathrm{Linear}(5D{\to}D) + \mathrm{RMSNorm}$ (131.1M) & $\mathrm{Linear}(5D{\to}D) + \mathrm{RMSNorm}$ (83.9M) \\
        Local depthwise conv & 2-tap dynamic grouped ($g{=}16$, 42.1M) & 2-tap dynamic grouped ($g{=}16$, 65.7M) & None (\texttt{conv\_kernel\_size=0}) \\
        \midrule
        \multicolumn{4}{@{}l}{\emph{Conditional Refinement Layer (CRL) \& Null Candidate Probe}} \\
        CRL query attn ($H_q$ / $d_h$) & $32$ Q / $128$ (reads final-layer $L{=}5$ 8KV, no write) & $32$ Q / $128$ (reads final-layer $L{=}5$ 8KV, no write) & $96$ Q / $128$ (reads final-layer $L{=}5$ 8KV, no write) \\
        CRL SwiGLU width $d_{\mathrm{crl}}$ & $4{,}096$ & $5{,}120$ & $4{,}096$ \\
        Pool $K$ / predecessors $K_a$ & $16$ / $4$ & $16$ / $4$ & $16$ / $4$ \\
        Null Candidate probe ($w_{\mathrm{null}}, \beta$) & $4{,}096 + N$ params ($4.1$K) & $5{,}120 + 7$ params ($5.1$K) & $4{,}096 + 5$ params ($4.1$K) \\
        Trainable params (Backbone / CRL / Total) & 1.09B / 100.7M / \textbf{1.19B} & 1.80B / 146.8M / \textbf{1.94B} & 1.64B / 167.8M / \textbf{1.81B} \\
        \bottomrule
      \end{tabular}%
    }
\end{table}

\paragraph{Drafter Architecture Details.}
\cref{tab:arch_specs} summarizes the target and drafter configurations. DLeap is independent of specific recall backbone design choices: it operates identically whether the parallel backbone includes or omits local depthwise convolutions (\cref{app:conv_ablation}), and whether position~0 holds the anchor token with positions $1,\dots,N$ predicting drafts as in DFlash~\cite{ICML'26:DFlash} or every position directly predicts a draft token starting from position~0 as in DSpark~\cite{misc'26:DSpark} (denoted \emph{Shift-1} in \cref{tab:arch_specs}).
\begin{itemize}
  \setlength{\itemsep}{2pt}
  \setlength{\parskip}{0pt}
  \item \textbf{Shared Vocabulary Modules \& Context Injection.} Across all targets, DLeap shares the frozen target token embedding matrix $E \in \mathbb{R}^{V \times D}$ and LM head $W_{\mathrm{out}} \in \mathbb{R}^{V \times D}$ without introducing trainable vocabulary parameters. Five intermediate target hidden states are concatenated and projected via a bias-free linear layer $\mathbb{R}^{5D} \to \mathbb{R}^{D}$ followed by RMSNorm, then injected into every backbone layer's key/value stream (full context KV on Qwen3-8B; sliding window $W{=}2{,}048$ on Qwen3.8-27B and Step-3.7-Flash) alongside bidirectional intra-block self-attention. For controlled comparisons on Qwen3-8B, all baselines (DFlash, DSpark with \texttt{markov\_rank=256} and confidence head, and DFlash~2 with \texttt{selector\_rank=256}) share the exact same 5-layer backbone dimensions ($D{=}4{,}096$, 32Q/8KV, $d_h{=}128$, SwiGLU $12{,}288$).
  \item \textbf{Grouped Dynamic Convolutions.} On Qwen3-8B and Qwen3.8-27B, DLeap (as well as DFlash~2 on Qwen3-8B, whereas DFlash and DSpark omit local convolutions) wraps both the attention and SwiGLU sublayers of each backbone layer with a causal 2-tap grouped dynamic depthwise convolution (\texttt{conv\_kernel\_size=2}, \texttt{conv\_group\_size=16}, acting strictly within the current draft block and never across context tokens); on Step-3.7-Flash, local convolutions are omitted (\texttt{conv\_kernel\_size=0}). Dynamic tap deltas are produced from the normed sublayer input via a zero-initialized projection, so every convolution starts as an exact identity at step~0.
  \item \textbf{CRL Layer Structure \& Initialization.} Attached after the final backbone layer ($L{=}5$), CRL consists of: (i) a predecessor embedding injection block $\mathrm{RMSNorm}_e$ and $W_e \in \mathbb{R}^{D \times D}$; (ii) pre-attention $\mathrm{RMSNorm}_1$, query projection $W_c^Q \in \mathbb{R}^{(H_q d_h) \times D}$, per-head query $\mathrm{RMSNorm}$, RoPE at sequence index $t_k$, and output projection $W_c^O \in \mathbb{R}^{D \times (H_q d_h)}$ (with no $W_c^K$ or $W_c^V$, directly reading the final backbone layer's cached $K^{(L)}, V^{(L)}$ without writing to KV cache); and (iii) pre-MLP $\mathrm{RMSNorm}_2$ followed by a SwiGLU FFN (\texttt{gate\_proj}, \texttt{up\_proj}, \texttt{down\_proj}) with hidden width $d_{\mathrm{crl}} = D$ ($4{,}096$ on Qwen3-8B and Step-3.7-Flash; $5{,}120$ on Qwen3.8-27B), whose output passes through the backbone's shared final RMSNorm before scoring with $W_{\mathrm{out}}$. All linear projections are bias-free. Critically, $W_e$, $W_c^O$, and \texttt{down\_proj} are zero-initialized so that CRL outputs match the unrefined backbone logits at initialization. Note that on Qwen3.8-27B ($D{=}5{,}120$), both the backbone and CRL use $H_q{=}32, H_{kv}{=}8, d_h{=}128$ ($Q$ width $4{,}096$, $KV$ width $1{,}024$), matching the official DFlash~2 drafter geometry.
  \item \textbf{Null Candidate Probe.} A single linear readout $w_{\mathrm{null}} \in \mathbb{R}^D$ plus per-position bias $\beta \in \mathbb{R}^N$ ($4{,}103$ parameters on Qwen3-8B Block~8; $4{,}111$ on Block~16; $5{,}127$ on Qwen3.8-27B Block~8; $4{,}101$ on Step-3.7-Flash) operates on detached normalized CRL features $\mathrm{sg}[x_k]$, initialized to zero and trained without weight decay.
\end{itemize}

\paragraph{Training Setup (Qwen3-8B).}
All DLeap modules (recall backbone, CRL, and the detached Null Candidate probe) are trained jointly under $\mathcal{L}_{\mathrm{total}} = \mathcal{L}_{\mathrm{recall}} + \mathcal{L}_{\mathrm{crl}} + \mathcal{L}_{\mathrm{null}}$ and exported into a single self-contained Hugging Face checkpoint with no external calibration artifacts. On Qwen3-8B, all compared drafters (DFlash, DSpark, DFlash~2, and DLeap) are trained from scratch on identical data constructed from official Open-PerfectBlend~\cite{misc'24:OpenPerfectBlend} prompts with responses regenerated by the corresponding target model, with sequences packed to length $8{,}192$, global batch size 8 packed sequences ($65{,}536$ tokens/step across 4 GPUs with 2 gradient accumulation steps), FSDP \texttt{FULL\_SHARD}, bfloat16 mixed precision, AdamW ($\beta_2{=}0.95$, weight decay $0.0$), and gradient norm clipping at $1.0$. For \emph{Block~8 ($N{=}7$)}, we train for 6 epochs with $2{,}048$ anchors per 8K sequence, position decay $\gamma{=}4.0$, and peak learning rate $6 \times 10^{-4}$ ($4\%$ linear warmup and cosine decay to $1 \times 10^{-4}$). For \emph{Block~16 ($N{=}15$)}, we train for 3 epochs with $1{,}024$ anchors per 8K sequence, position decay $\gamma{=}7.0$, and constant learning rate $6 \times 10^{-4}$. Each baseline follows its respective training objective under the same position decay $w_k$: DFlash uses cross-entropy (CE), DFlash~2 combines backbone CE with candidate selector CE, and DSpark uses $0.1\,\mathcal{L}_{\mathrm{ce}} + 0.9\,\mathcal{L}_{\mathrm{tv}}$ alongside binary cross-entropy for its confidence head.

\paragraph{Serving Infrastructure.}
All end-to-end throughput benchmarks on Qwen3-8B and Qwen3.8-27B run on a single NVIDIA H200 GPU in vLLM~V1 with continuous batching, \texttt{max\_num\_batched\_tokens=16384}, prefix caching disabled, and \texttt{FULL} CUDA Graph capture for both target verification and drafter execution. Inside the drafter CUDA Graph, CRL query preparation, top-$K$ candidate and Null Candidate scoring, and the $N$-step table walk execute entirely on GPU via fused custom kernels with zero CPU--GPU synchronization.